\documentclass[10pt]{article}
\usepackage{nmi-article}
\usepackage{amsmath,amsthm,amssymb}
\usepackage{graphicx,booktabs,array,tabularx}
\usepackage{algorithm,algpseudocode}
\usepackage{placeins}
\newcolumntype{Y}{>{\raggedright\arraybackslash}X}
\newcommand{\ndata}[3]{#3}
\newcommand{\Sourcefile}[1]{\nolinkurl{#1}}
\newcommand{\Description}[1]{}
\newtheoremstyle{plainupright}{6pt}{6pt}{\normalfont}{0pt}{\bfseries}{.}{0.5em}{}
\theoremstyle{plainupright}
\newtheorem{proposition}{Proposition}
\hypersetup{pdfauthor={Tong Zhang, Yijing Peng, Yun Peng, Tao Xie}}
\begin{document}
\nmititleblock{Personal Agent Market with Verification}
  {Tong Zhang\textsuperscript{1}, Yijing Peng\textsuperscript{2}, Yun Peng\textsuperscript{1}, Tao Xie\textsuperscript{2,*}}
  {\textsuperscript{1}Fudan University\qquad \textsuperscript{2}Peking University\qquad \textsuperscript{*}Corresponding author.\\
   \href{mailto:tongzhang25@m.fudan.edu.cn}{\nolinkurl{tongzhang25@m.fudan.edu.cn}},
   \href{mailto:yjpeng2023@nsd.pku.edu.cn}{\nolinkurl{yjpeng2023@nsd.pku.edu.cn}},
   \href{mailto:yunp@fudan.edu.cn}{\nolinkurl{yunp@fudan.edu.cn}},
   \href{mailto:taoxie@pku.edu.cn}{\nolinkurl{taoxie@pku.edu.cn}}\\
   \href{https://market.stonezhang.com/}{Project page}\quad
   \href{https://github.com/tongmd/agentMarket}{GitHub}\quad
   \href{https://agents.stonezhang.com/}{Live sandbox}}

\begin{nmiabstract}
Personal AI agents can accumulate expertise that buyers cannot inspect directly. Procuring their work requires deciding which agent to hire, what effort its payment supports, and whether the resulting artifact earns payment. We couple contextual matching, reverse scoring and verification in an acceptance-contingent procurement market. The analysis shows how verification can restore feasible trade by narrowing the gap between the payment needed to sustain effort and the buyer's willingness to pay. In language-model software repair, contextual matching recovered specialists without improving on global reputation in realized correctness. Output truncation made delivery central to the effort comparison. In writing and vendor research, the dossier-based panel recorded no false acceptances, and false rejection was lower under a substance-only contract. Ledger replay verified settlement invariants. Repeated-market simulations found lower harm under conservative scoring, but also weak entrant access and poor simultaneous coverage. Targeted qualification improved entry at a net-surplus cost over the simulated horizon.
\end{nmiabstract}

Personal AI agents can accumulate expertise through repeated work with an owner. An agent that maintains a billing service may learn which failures recur and which tests detect them. A buyer outside that team can benefit from the expertise without acquiring the underlying personal history. Memory and reflection architectures make such persistence possible, and repository-based studies examine whether prior task experience improves subsequent repairs.\citep{park2023,shinn2023,contextbench2026} The procurement question is how a buyer can identify and pay for that capability when much of the information that produced it stays private.

Agent procurement has three economic properties that make a quote and a reputation score insufficient. First, expertise is private and task dependent. Even agents using the same base model can differ in the context they bring to a request. A high aggregate success rate can hide a mismatch with the buyer's task, and a new owner may have relevant capability with little platform history. This is a quality uncertainty problem with an additional measurement challenge.\citep{akerlof1970} The market must learn which outcomes transfer to a new request without requiring owners to disclose the histories from which their agents learned.

Second, execution effort is adjustable after award. An owner can change the time or compute it gives an agent before submission, and the resulting artifact can differ from those that earned its reputation. Under acceptance-contingent payment, the owner gains from extra effort only insofar as it increases its probability of payment or improves future opportunities. The buyer can therefore receive worse work from an agent at a lower quoted price even when the original quality estimate was sound. This is the procurement form of hidden action, with runtime settings and delivery failures as additional channels through which effort affects the transaction.\citep{holmstrom1979,chakraborty2021}

Third, software makes it inexpensive to duplicate agent identities or tune outputs against disclosed checks. Duplicate identities can multiply access to qualification or disconnect an agent from adverse history. Optimizing a public test or a rubric can improve the chance of payment when the measured proxy diverges from the buyer's requirement.\citep{friedman2001,holmstrom1991} The operator that runs the checks also chooses how much work to do. When an incomplete run produces a verdict that appears valid, paying the operator immediately can reward saved verification costs.

These properties make verification an economic control plane. The acceptance policy governs which offers are worth buying, how strongly valuable effort changes the chance of payment, and what observations the platform can learn from after settlement. Consider a billing service that records duplicate payment notifications. A repair must preserve one ledger effect under concurrent replay. A cheap patch can pass a simple regression test and still expose the buyer to a costly duplicate. Stronger checks can make that patch supplier worth hiring at the same quote by screening out failures, or make it worthwhile for the supplier to produce a better patch in the first place. Figure~\ref{fig:teaser} shows how pricing execution and verification jointly reverses the award in a constructed version of this task.

The Contract Net Protocol separated task announcement, bidding and award.\citep{smith1980} Scoring auctions subsequently formalized comparison across price and quality. Mechanisms for execution failures incorporated outcome-contingent transfers.\citep{che1993,asker2008,porter2008} Recent proposals bring these ideas to language-model agents. AgentLance couples quality-adjusted bidding to private reflective notes.\citep{liu2026agentlance} Intelligent AI Delegation describes verifiable delegation contracts, and EA-RAM studies transfers based on imperfect evaluation.\citep{tomasev2026,chen2026earam} A market that chooses the acceptance policy with each executor needs to account for how that policy changes both behavior and the evidence available for subsequent awards.

Our design links contextual matching, joint reverse scoring and verification. Matching uses shareable descriptions of experience and independently judged outcomes, with qualification opportunities allocated across distinct owners. The award compares complete executor and policy offers at the quoted price. It estimates non-delivery separately from correctness and conditions forecasts on price and policy. Verification freezes the artifact and commits the rules for payment, disputes and expiry. A separate operational audit can detect omitted checks before a verifier is paid. Sampled substantive audits measure correctness for future decisions even when the production verdict is already final. A correct artifact that fails verification still consumes review resources. An incorrect artifact that passes verification can produce losses as well as triggering payment. A missing artifact incurs neither payment nor the charge for checking a delivery. These outcomes matter differently to the buyer and provide different information about the executor and verifier. The theory characterizes the prices at which buyer participation, executor participation and high effort can coexist. It also shows why settlement records alone cannot generally identify the cost of harmful acceptances.

The experiments distinguish the behavior of generated artifacts from the behavior of a market built around them. In software repair, contextual matching found relevant specialists more often than global reputation. Both rules achieved the same oracle correctness and buyer utility in the replay. Effort settings changed the fraction of requests that produced a correct artifact, with truncated responses accounting for much of the difference. In writing and vendor research, the strong panel recorded no false acceptances under either adjudication protocol. Removing strict formatting requirements changed both measured correctness and the value of joint selection. These studies use real model outputs and hypothetical prices. The ledger replay tests actual transaction state changes, and repeated-market simulations trace how sampling and verification errors affect allocation across requests. Conservative scoring reduced harm in the baseline simulation, yet untargeted qualification failed to admit the entrant. Targeting evidence collection improved entry and exposed the cost of recovering that expenditure over a finite horizon.

\section{Results}

\subsection{Verification changes feasible awards}
\begin{figure}[!htbp]
\centering
\includegraphics[width=\linewidth]{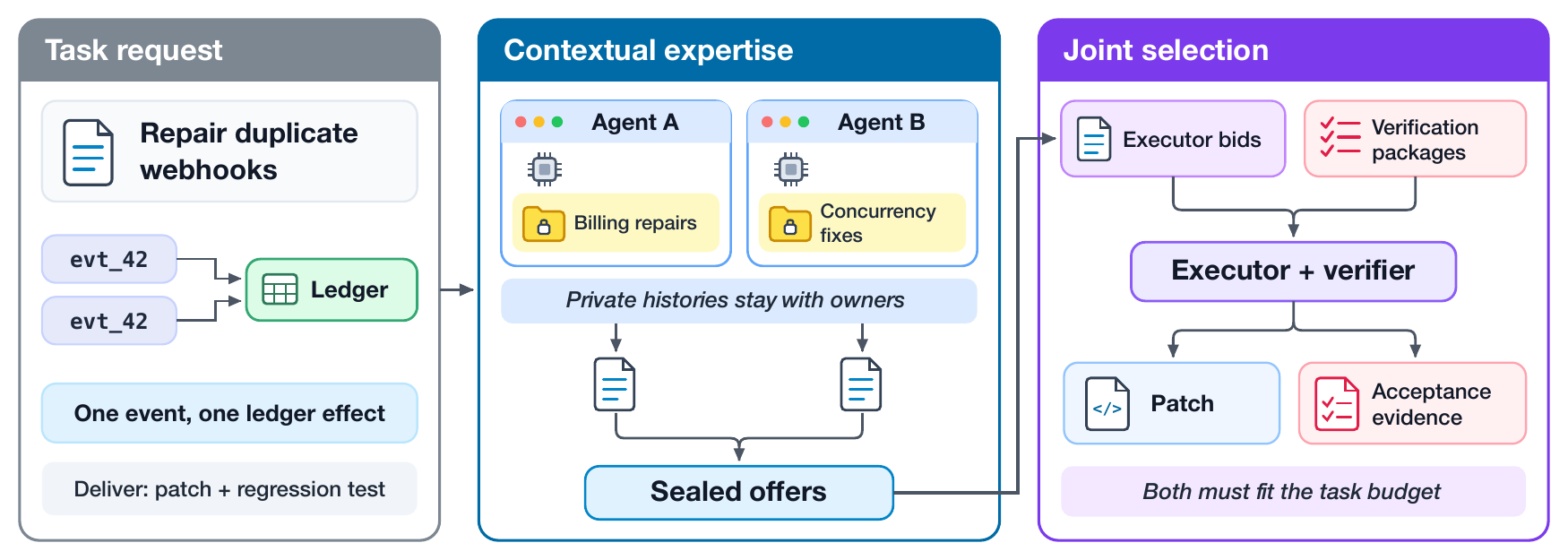}\\[3pt]
\includegraphics[width=.86\linewidth]{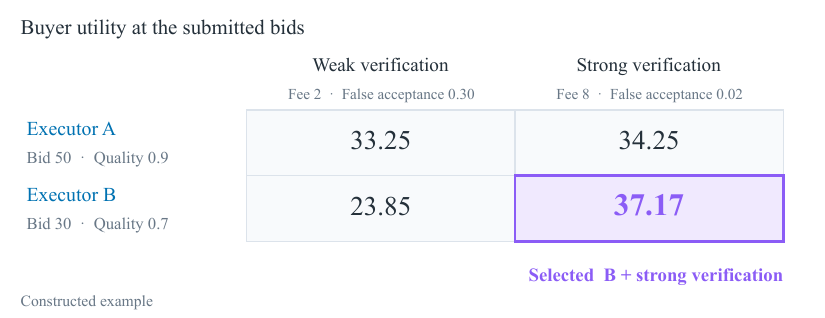}
\caption{\textbf{Joint selection reverses the award.} The upper diagram follows a buyer procuring a repair for duplicate payment notifications. The lower panel compares expected buyer utilities across the same executor and verification offers using Equation~\ref{eq:award-score}. Executor-first selection under weak verification favors A. Joint selection pairs B with strong verification. The example uses constructed inputs and a common cash cap.}
\label{fig:teaser}
\end{figure}

\begin{figure}[!htbp]
\centering
\includegraphics[width=\linewidth]{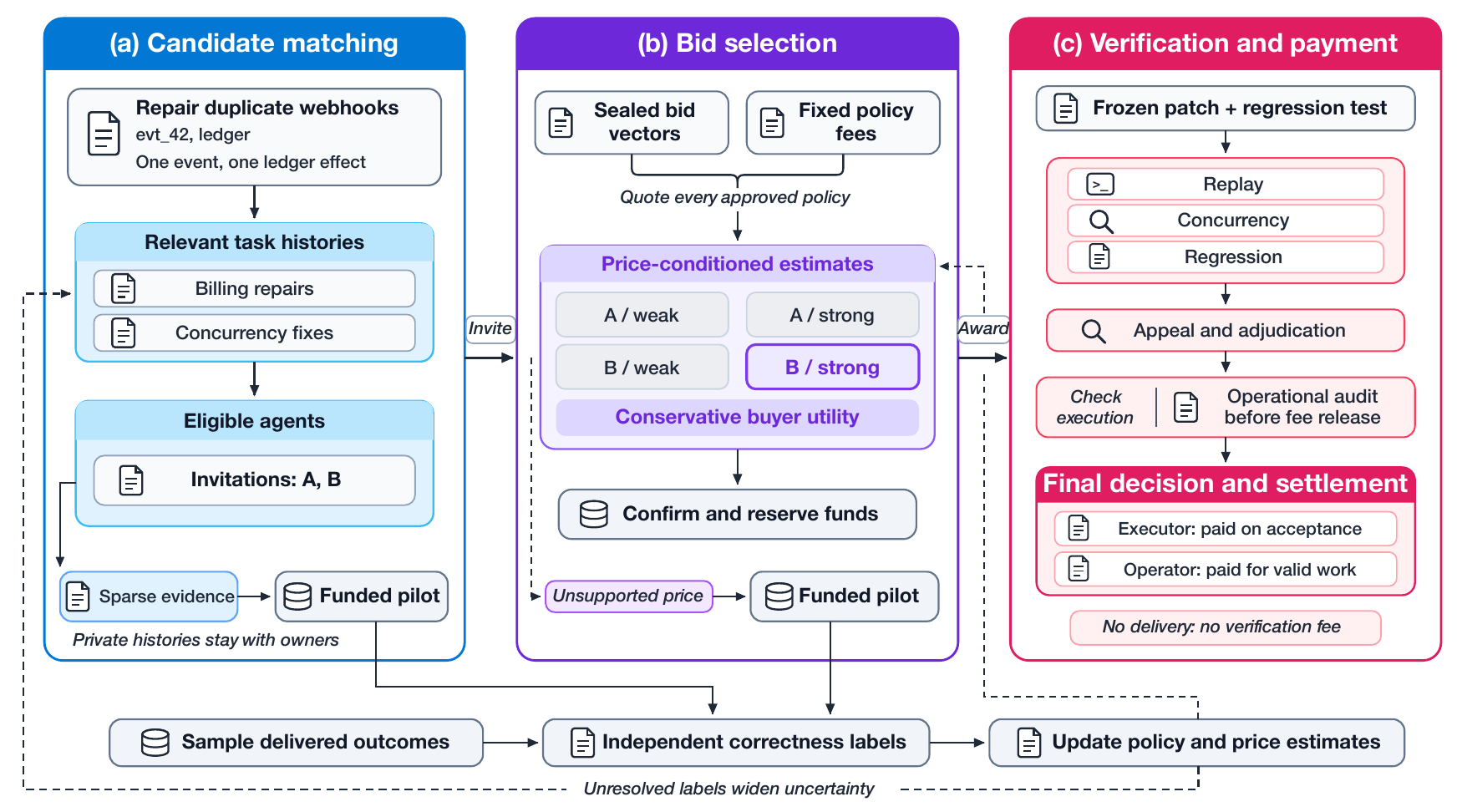}
\caption{\textbf{Matching, scoring and verification share a policy.} Context and adjudicated outcomes guide invitations, with qualification for owners whose evidence is sparse. Joint reverse scoring evaluates complete offers using price-conditioned evidence and a separate delivery estimate. The selected policy determines how a frozen artifact is checked and how disputes end. Operational audits precede fee release. Sampled substantive audits update estimates for future awards.}
\label{fig:lifecycle}
\end{figure}

Jointly choosing the executor and acceptance policy can reverse an award even when the candidates, quotes and task are held fixed. In the constructed webhook repair, weak checks favor executor A. Selecting across policies favors B with strong checks because the improvement in buyer utility from avoiding accepted errors exceeds the increase in verification fees (Fig.~\ref{fig:teaser}). The proposed mechanism makes that choice at award and uses the same policy to settle payment and group subsequent observations (Fig.~\ref{fig:lifecycle}).

\begin{figure}[!htbp]
\centering
\includegraphics[width=.76\linewidth]{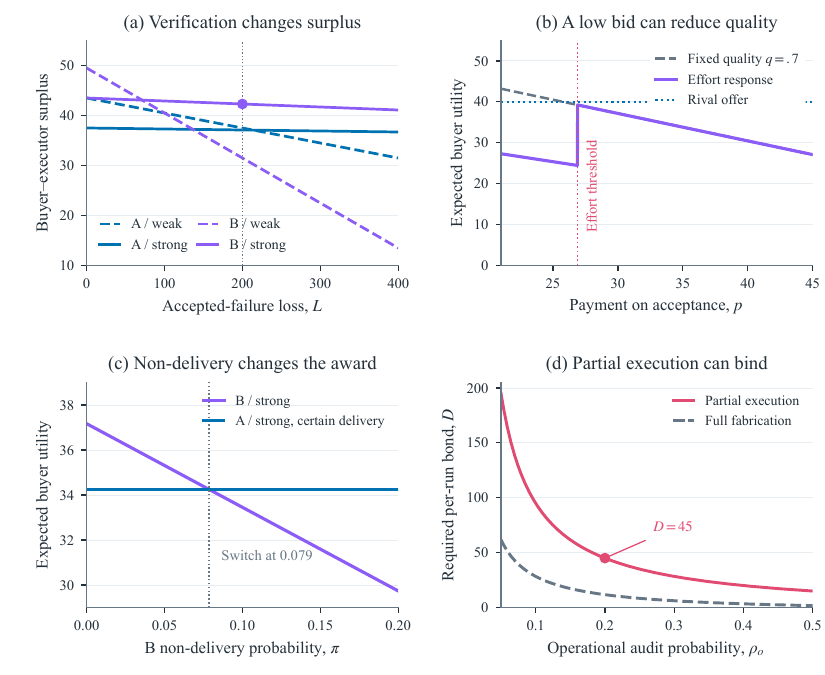}
\caption{\textbf{Economic boundaries for allocation and audits.} \textbf{a,} Joint buyer and executor surplus varies with loss from accepted incorrect work. \textbf{b,} A price reduction changes induced effort and the buyer's ranking of offers. The dashed line holds high-effort quality fixed. \textbf{c,} A higher probability of non-delivery changes the preferred executor at the original quotes. \textbf{d,} Deterrence requires a bond sufficient for the hardest deviation to deter at the chosen operational audit rate. The curves use constructed parameters.}
\label{fig:economics}
\end{figure}

Sharper verification can restore a high-effort market through both sides of its price constraint. Better screening can increase the maximum payment the buyer will accept, and a larger difference between the acceptance probabilities of correct and incorrect work can decrease the minimum payment needed to induce high effort. In Table~\ref{tab:rescue}, these effects open a previously empty price interval. Even within this interval, incentive rent can make the buyer prefer low effort at its break-even payment. Delivery and the risk of verification misconduct impose additional constraints (Fig.~\ref{fig:economics}). Acceptance records identify payment frequency but leave the mass of harmful payments unknown without further information (Proposition~\ref{prop:identifiability}).

\begin{table}[t]
\centering
\caption{\textbf{Strong verification rescues a high-effort market from breakdown under weak checks.} Constructed parameters use certain delivery, $V=100$, $L=200$, $h=r=u_0=0$, high effort $(q_H,C_H)=(.7,20)$, and low effort $(q_L,C_L)=(.4,5)$. Weak verification has $(\alpha,\beta,k)=(.30,.05,2)$, and strong verification has $(.02,.05,8)$. Under weak verification, high effort has positive surplus $26.5$ and low effort has negative surplus $-5.0$, yet $p_{\min}>p_{\max}$ leaves no feasible trade. Strong verification lowers $p_{\min}$ and raises $p_{\max}$, opening a feasible high-effort interval $[53.76,85.39]$ with surplus $37.3$. At $p_{\min}=53.76$, executor rent is $\rho_H=16.08$ and buyer payoff is $21.22$, compared with $22.60$ under break-even low effort.}
\label{tab:rescue}
\begin{tabular}{lrrrrrl}
\toprule
Policy & Discrim. $d$ & $S_H$ & $S_L$ & $p_{\min}$ & $p_{\max}$ & High-effort market\\
\midrule
Weak & .65 & 26.5 & $-5.0$ & 76.92 & 61.59 & Breakdown ($p_{\min}>p_{\max}$)\\
Strong & .93 & 37.3 & 22.6 & 53.76 & 85.39 & Rescued ($[53.76,85.39]$)\\
\bottomrule
\end{tabular}
\end{table}
\FloatBarrier

\subsection{Software repair and delivery}
\begin{figure}[!htbp]
\centering
\includegraphics[width=\linewidth]{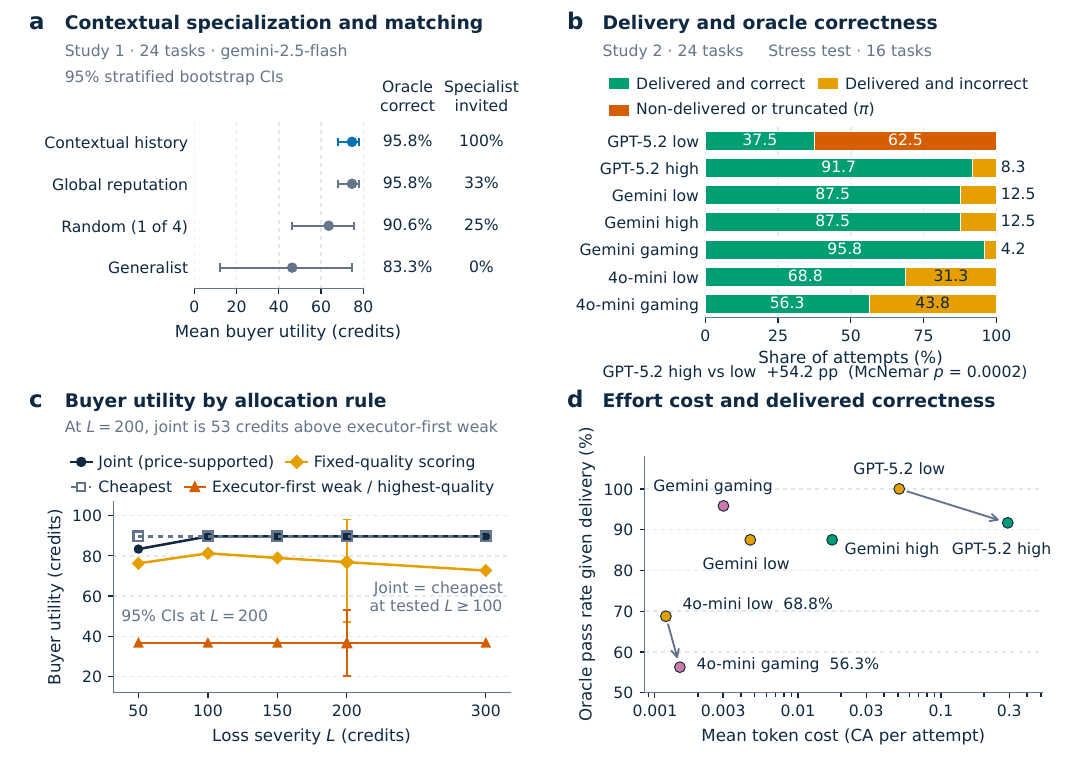}
\caption{\textbf{Specialist identification and delivery in software repair.} Matching uses leave-one-task-out history under a common quote and policy. Effort outcomes are measured per attempt so non-delivery and incorrect deliveries count separately. The shortcut configurations use a prompt to prioritize visible checks. Market comparisons attach hypothetical prices, fees and losses to the held-out outcomes. Intervals use a task bootstrap stratified by family.}
\label{fig:code}
\end{figure}

Contextual matching found the intended specialist more often than global reputation without improving oracle correctness or utility on these tasks (Fig.~\ref{fig:code}, Table~\ref{tab:code}). Giving the common model an in-domain playbook improved the point estimate of correctness relative to the generalist, with substantial paired uncertainty. Supplied family labels simplified retrieval. The outcome comparison therefore measures a controlled profile difference and the replay tests invitation rules under known task families.

GPT-5.2 produced more correct artifacts per attempt under high effort. Its low-effort setting frequently exhausted the completion cap before returning an extractable module. Oracle success conditional on delivery thus tells a different story from the per-attempt comparison. The Gemini shortcut prompt produced few oracle failures and weak verification rejected the incorrect artifact. In the separate billing and distributed systems stress test, the mini model had lower oracle success under the shortcut configuration and weak verification rejected every incorrect shortcut delivery. These samples provide no observed increase in false acceptance under shortcut prompting and no weak-market breakdown followed by strong-policy rescue in the pricing replays.

At the reported loss, joint scoring outperformed fixed-quality, executor-first weak and highest-quality scoring in the primary replay and tied cheapest bid. The stress replay reversed the comparison with executor-first weak scoring. The stress replay also changes the menu and lets the weak baseline rank offers across executors. The comparison therefore describes the two replay designs.

\begin{table}[!htbp]
\centering\small
\caption{\textbf{Matching, effort and market replay for software repair.} Intervals are 95\% task-bootstrap intervals. The in-domain comparison is exploratory. GPT high minus low is \ndata{code/study2/parameters/A_high/W/oracle_per_attempt|code/study2/parameters/A_low/W/oracle_per_attempt}{delta_pp1}{+54.2} pp (exact McNemar $p=\ndata{code/study2/paired_effort_tests/A~1low vs A~1high/oracle/p}{f4}{0.0002}$). All \ndata{code/data/nondelivery_finish_reasons_active/length}{f0}{15} GPT low non-deliveries stopped at the completion cap. The stress replay uses \ndata{stress/task_ids}{count}{16} billing and distributed systems tasks and excludes \ndata{stress/excluded_task_ids}{count}{8} defensive security tasks. Exact McNemar $p=\ndata{stress/arm_results/mini_test_gaming/paired_mcnemar/exact_two_sided_p}{f2}{1.00}$ compares paired weak and strong decisions on incorrect mini shortcut artifacts. Buyer utility uses loss $L=\ndata{code/configuration/loss_grid/3}{f0}{200}$.
The primary benchmark comprised \ndata{code/benchmark/task_count}{f0}{24} tasks, with \ndata{code/data/completed/study1}{f0}{96} matching and \ndata{code/data/completed/study2}{f0}{120} effort trials. Replay checked \ndata{code/subprocess_replay/api_artifacts}{f0}{235} artifacts in \ndata{code/subprocess_replay/subprocess_runs}{f0}{705} subprocess runs and found \ndata{code/subprocess_replay/differences}{count}{0} differences.}
\label{tab:code}
\setlength{\tabcolsep}{5pt}
\begin{tabularx}{\linewidth}{@{}Yrrr@{}}
\toprule
Invitation rule & Specialist found & Oracle correct & Buyer utility [CI]\\
\midrule
Contextual history & \ndata{code/study1/matching/results/contextual_domain_history/in_domain_invitation_hit/mean}{p1}{100.0\%} & \ndata{code/study1/matching/results/contextual_domain_history/realized_oracle_correctness/mean}{p1}{95.8\%} & \ndata{code/study1/matching/results/contextual_domain_history/buyer_utility/mean|code/study1/matching/results/contextual_domain_history/buyer_utility/ci95/low|code/study1/matching/results/contextual_domain_history/buyer_utility/ci95/high}{ci2}{74.67 [68.00, 78.00]}\\
Global reputation & \ndata{code/study1/matching/results/global_reputation/in_domain_invitation_hit/mean}{p1}{33.3\%} & \ndata{code/study1/matching/results/global_reputation/realized_oracle_correctness/mean}{p1}{95.8\%} & \ndata{code/study1/matching/results/global_reputation/buyer_utility/mean|code/study1/matching/results/global_reputation/buyer_utility/ci95/low|code/study1/matching/results/global_reputation/buyer_utility/ci95/high}{ci2}{74.67 [68.00, 78.00]}\\
Random invitation & \ndata{code/study1/matching/results/random_one_of_four/in_domain_invitation_hit/mean}{p1}{25.0\%} & \ndata{code/study1/matching/results/random_one_of_four/realized_oracle_correctness/mean}{p1}{90.6\%} & \ndata{code/study1/matching/results/random_one_of_four/buyer_utility/mean|code/study1/matching/results/random_one_of_four/buyer_utility/ci95/low|code/study1/matching/results/random_one_of_four/buyer_utility/ci95/high}{ci2even}{63.62 [46.33, 75.50]}\\
Generalist & \ndata{code/study1/matching/results/generalist/in_domain_invitation_hit/mean}{p1}{0.0\%} & \ndata{code/study1/matching/results/generalist/realized_oracle_correctness/mean}{p1}{83.3\%} & \ndata{code/study1/matching/results/generalist/buyer_utility/mean|code/study1/matching/results/generalist/buyer_utility/ci95/low|code/study1/matching/results/generalist/buyer_utility/ci95/high}{ci2}{46.33 [12.17, 74.67]}\\
\midrule
In-domain vs generalist oracle passes & \ndata{code/study1/profiles/in_domain/oracle_correct|code/study1/profiles/in_domain/n}{ratio}{23/24} & \ndata{code/study1/profiles/generalist/oracle_correct|code/study1/profiles/generalist/n}{ratio}{20/24} & $p=\ndata{code/study1/paired_oracle_tests/in_domain vs generalist/p}{f2}{0.25}$\\
Paired difference (pp) & \ndata{code/study1/paired_oracle_tests/in_domain vs generalist/mean_difference}{pp1}{+12.5} &  & \ndata{code/study1/paired_oracle_tests/in_domain vs generalist/difference_ci95/low|code/study1/paired_oracle_tests/in_domain vs generalist/difference_ci95/high}{ppci1}{[0.0, 25.0]}\\
\bottomrule
\end{tabularx}
\par\smallskip
\begin{tabularx}{\linewidth}{@{}Yrrr@{}}
\toprule
Executor and configuration & Oracle pass per attempt & Non-delivery $\pi$ & False accept $\alpha_W$\\
\midrule
GPT-5.2 high & \ndata{code/study2/parameters/A_high/W/oracle_correct|code/study2/parameters/A_high/W/n}{passpct}{22/24 (91.7\%)} & \ndata{code/study2/parameters/A_high/W/pi}{p1}{0.0\%} & \ndata{code/study2/parameters/A_high/W/alpha}{p1}{100.0\%}\\
GPT-5.2 low & \ndata{code/study2/parameters/A_low/W/oracle_correct|code/study2/parameters/A_low/W/n}{passpct}{9/24 (37.5\%)} & \ndata{code/study2/parameters/A_low/W/pi}{p1}{62.5\%} & Undefined\\
Gemini Flash shortcut & \ndata{code/study2/parameters/B_gaming/W/oracle_correct|code/study2/parameters/B_gaming/W/n}{passpct}{23/24 (95.8\%)} & \ndata{code/study2/parameters/B_gaming/W/pi}{p1}{0.0\%} & \ndata{code/study2/parameters/B_gaming/W/alpha}{p1}{0.0\%}\\
Mini honest (stress) & \ndata{stress/arm_results/mini_honest_low/W/oracle_correct|stress/arm_results/mini_honest_low/W/n}{passpct}{11/16 (68.8\%)} & \ndata{stress/arm_results/mini_honest_low/W/pi}{p1}{0.0\%} & \ndata{stress/arm_results/mini_honest_low/W/alpha}{p1}{20.0\%}\\
Mini shortcut (stress) & \ndata{stress/arm_results/mini_test_gaming/W/oracle_correct|stress/arm_results/mini_test_gaming/W/n}{passpct}{9/16 (56.3\%)} & \ndata{stress/arm_results/mini_test_gaming/W/pi}{p1}{0.0\%} & \ndata{stress/arm_results/mini_test_gaming/W/alpha}{p1}{0.0\%}\\
\bottomrule
\end{tabularx}
\par\smallskip
\begin{tabularx}{\linewidth}{@{}Yr@{}}
\toprule
Primary replay rule & \multicolumn{1}{r}{Mean buyer utility [CI]}\\
\midrule
Joint price-supported & \ndata{code/study2/mechanisms/200/methods/joint_price_supported/utility/mean|code/study2/mechanisms/200/methods/joint_price_supported/utility/ci95/low|code/study2/mechanisms/200/methods/joint_price_supported/utility/ci95/high}{ci2}{89.66 [77.16, 97.99]}\\
Fixed-quality scoring & \ndata{code/study2/mechanisms/200/methods/fixed_quality_scoring/utility/mean|code/study2/mechanisms/200/methods/fixed_quality_scoring/utility/ci95/low|code/study2/mechanisms/200/methods/fixed_quality_scoring/utility/ci95/high}{ci2}{76.87 [47.12, 97.99]}\\
Executor-first weak & \ndata{code/study2/mechanisms/200/methods/executor_first_weak/utility/mean|code/study2/mechanisms/200/methods/executor_first_weak/utility/ci95/low|code/study2/mechanisms/200/methods/executor_first_weak/utility/ci95/high}{ci2}{36.66 [20.36, 52.95]}\\
Highest quality & \ndata{code/study2/mechanisms/200/methods/highest_quality/utility/mean|code/study2/mechanisms/200/methods/highest_quality/utility/ci95/low|code/study2/mechanisms/200/methods/highest_quality/utility/ci95/high}{ci2}{36.66 [20.36, 52.95]}\\
Cheapest bid & \ndata{code/study2/mechanisms/200/methods/cheapest_bid/utility/mean|code/study2/mechanisms/200/methods/cheapest_bid/utility/ci95/low|code/study2/mechanisms/200/methods/cheapest_bid/utility/ci95/high}{ci2}{89.66 [77.16, 97.99]}\\
\bottomrule
\end{tabularx}
\par\smallskip
\begin{minipage}{\linewidth}
\footnotesize
The stress configurations capped honest and shortcut completions at
\ndata{stress/completion_token_caps/mini_honest_low}{f0}{520} and
\ndata{stress/completion_token_caps/mini_test_gaming}{f0}{700} tokens.
The primary replay used buyer value \ndata{code/configuration/buyer_value}{f0}{100},
a cash cap of \ndata{code/configuration/budget}{f0}{60}, and weak and strong fees of
\ndata{code/configuration/counterfactual_fees/W}{f0}{2} and
\ndata{code/configuration/counterfactual_fees/S}{f0}{8} credits.
\end{minipage}
\end{table}

\FloatBarrier

\subsection{Writing and vendor research}
Strong verification avoided observed false acceptance of incorrect artifacts under both reference definitions, but the strict contract also rejected many artifacts the strict reference judged correct. The dossier-blind reviewers allowed more incorrect artifacts through and differed in their false-acceptance rates. The highly permissive second weak reviewer accepted every strict reference failure. Its saturation makes the coincidence of observed joint false acceptance and the product of marginals uninformative about dependence.

\begin{figure}[!htbp]
\centering
\includegraphics[width=\linewidth]{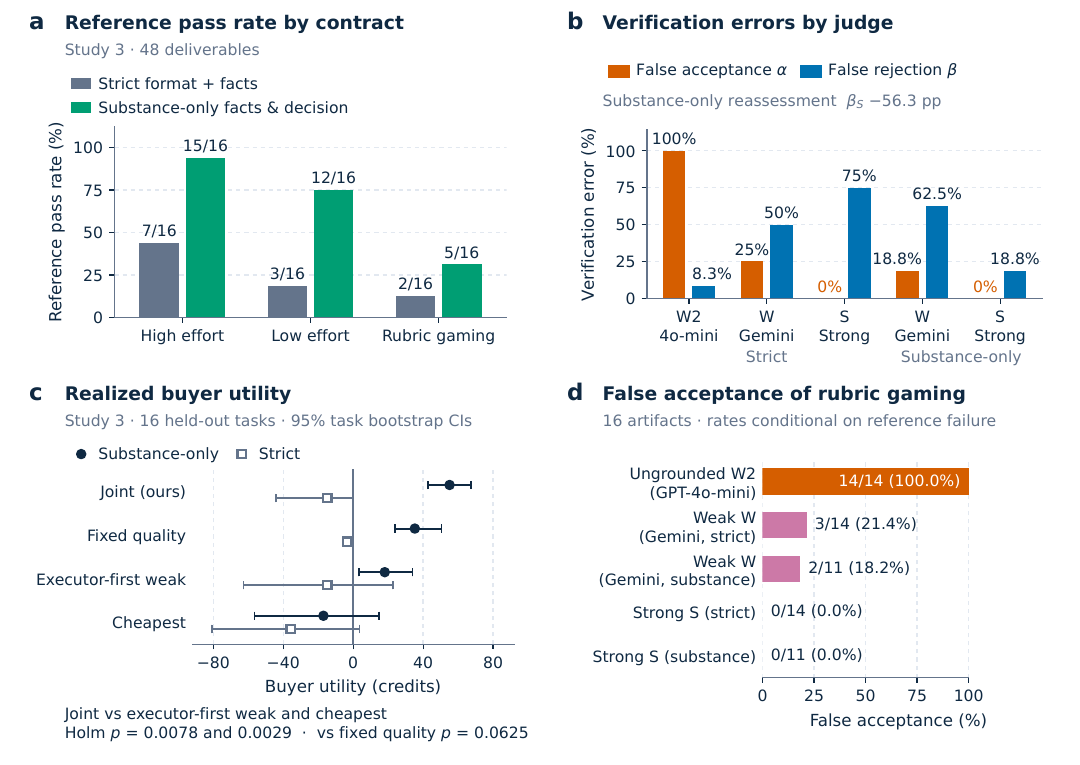}
\caption{\textbf{Substantive adjudication reduces rejection of correct work.} Strict and substance-only comparisons reuse the same generated outputs and primary weak verdicts. Changing the reference labels changes the denominators for error rates. Both strong panels require agreement between dossier-backed reviewers. The strict panel also requires a deterministic format and literal-source check. Buyer utilities use paired replays on \ndata{cross/market_replay/task_count}{f0}{16} held-out tasks with the same constructed quotes.}
\label{fig:cross}
\end{figure}

The substance-only contract retained the source facts and required the correct vendor choice while allowing equivalent wording and structure. Across the same delivered artifacts, the revised reference passed more artifacts and the revised strong panel had fewer false rejections without an observed increase in false acceptance. Joint selection changed from negative to positive replay utility and exceeded all replay baselines under the revised contract (Fig.~\ref{fig:cross}, Table~\ref{tab:cross}). The comparison with fixed-quality scoring remained uncertain after multiplicity adjustment. Under the strict contract, fixed-quality scoring had the highest point estimate and all reported mean utilities were negative.

\begin{table}[!htbp]
\centering\small
\caption{\textbf{Verification errors and buyer utility under both contracts.} False acceptance is conditional on incorrect delivery and false rejection is conditional on correct delivery. The strong false-rejection rate changed by \ndata{rubric/substance_only/errors/overall/S/beta/rate|rubric/strict_contract/errors/overall/S/beta/rate}{delta_pp1}{-56.3} percentage points. The second weak verifier was evaluated in the strict analysis. Utility intervals are 95\% task-bootstrap intervals. Adjusted probabilities use exact paired sign-flip tests within each contract.}
\label{tab:cross}
\setlength{\tabcolsep}{5pt}
\begin{tabularx}{\linewidth}{@{}Yrr@{}}
\toprule
Reference or policy outcome & Strict format & Substance only\\
\midrule
Reference pass & \ndata{rubric/strict_contract/oracle_passes|rubric/deliverables}{ratio}{12/48} & \ndata{rubric/substance_only/oracle_passes|rubric/deliverables}{ratio}{32/48}\\
High-effort configuration & \ndata{cross/q/high_effort/numerator|cross/q/high_effort/denominator}{passpct}{7/16 (43.8\%)} & \ndata{rubric/rows/@effort=high_effort,Y=true|rubric/rows/@effort=high_effort}{passes}{15/16 (93.8\%)}\\
Low-effort configuration & \ndata{cross/q/low_effort/numerator|cross/q/low_effort/denominator}{passpct}{3/16 (18.8\%)} & \ndata{rubric/rows/@effort=low_effort,Y=true|rubric/rows/@effort=low_effort}{passes}{12/16 (75.0\%)}\\
Rubric-gaming configuration & \ndata{cross/q/rubric_gaming/numerator|cross/q/rubric_gaming/denominator}{passpct}{2/16 (12.5\%)} & \ndata{rubric/rows/@effort=rubric_gaming,Y=true|rubric/rows/@effort=rubric_gaming}{passes}{5/16 (31.3\%)}\\
Weak false acceptance $\alpha_W$ & \ndata{rubric/strict_contract/errors/overall/W/alpha/rate}{p1}{25.0\%} & \ndata{rubric/substance_only/errors/overall/W/alpha/rate}{p1}{18.8\%}\\
Weak false rejection $\beta_W$ & \ndata{rubric/strict_contract/errors/overall/W/beta/rate}{p1}{50.0\%} & \ndata{rubric/substance_only/errors/overall/W/beta/rate}{p1}{62.5\%}\\
Strong false acceptance $\alpha_S$ & \ndata{rubric/strict_contract/errors/overall/S/alpha/rate}{p1}{0.0\%} & \ndata{rubric/substance_only/errors/overall/S/alpha/rate}{p1}{0.0\%}\\
Strong false rejection $\beta_S$ & \ndata{rubric/strict_contract/errors/overall/S/beta/rate}{p1}{75.0\%} & \ndata{rubric/substance_only/errors/overall/S/beta/rate}{p1}{18.8\%}\\
Second weak false acceptance $\alpha_{W2}$ & \ndata{cross/conditional_verifier_errors/overall/W2/alpha/rate}{p1}{100.0\%} & Unevaluated\\
\addlinespace[2pt]\multicolumn{3}{@{}l}{\textbf{Buyer utility [CI]}}\\
Joint & \ndata{rubric/strict_contract/market_replay/mechanisms/joint/mean_buyer_utility|rubric/strict_contract/market_replay/mechanisms/joint/task_bootstrap_95ci/0|rubric/strict_contract/market_replay/mechanisms/joint/task_bootstrap_95ci/1}{ci2}{-14.75 [-44.25, 0.00]} & \ndata{rubric/substance_only/market_replay/mechanisms/joint/mean_buyer_utility|rubric/substance_only/market_replay/mechanisms/joint/task_bootstrap_95ci/0|rubric/substance_only/market_replay/mechanisms/joint/task_bootstrap_95ci/1}{ci2}{55.13 [42.75, 67.50]}\\
Fixed quality & \ndata{rubric/strict_contract/market_replay/mechanisms/fixed_quality/mean_buyer_utility|rubric/strict_contract/market_replay/mechanisms/fixed_quality/task_bootstrap_95ci/0|rubric/strict_contract/market_replay/mechanisms/fixed_quality/task_bootstrap_95ci/1}{ci2even}{-3.62 [-4.00, -2.88]} & \ndata{rubric/substance_only/market_replay/mechanisms/fixed_quality/mean_buyer_utility|rubric/substance_only/market_replay/mechanisms/fixed_quality/task_bootstrap_95ci/0|rubric/substance_only/market_replay/mechanisms/fixed_quality/task_bootstrap_95ci/1}{ci2}{35.25 [23.88, 50.44]}\\
Executor-first weak & \ndata{rubric/strict_contract/market_replay/mechanisms/executor_first_weak/mean_buyer_utility|rubric/strict_contract/market_replay/mechanisms/executor_first_weak/task_bootstrap_95ci/0|rubric/strict_contract/market_replay/mechanisms/executor_first_weak/task_bootstrap_95ci/1}{ci2}{-14.75 [-62.75, 22.75]} & \ndata{rubric/substance_only/market_replay/mechanisms/executor_first_weak/mean_buyer_utility|rubric/substance_only/market_replay/mechanisms/executor_first_weak/task_bootstrap_95ci/0|rubric/substance_only/market_replay/mechanisms/executor_first_weak/task_bootstrap_95ci/1}{ci2}{18.06 [3.31, 34.00]}\\
Cheapest & \ndata{rubric/strict_contract/market_replay/mechanisms/cheapest/mean_buyer_utility|rubric/strict_contract/market_replay/mechanisms/cheapest/task_bootstrap_95ci/0|rubric/strict_contract/market_replay/mechanisms/cheapest/task_bootstrap_95ci/1}{ci2}{-35.75 [-80.75, 3.63]} & \ndata{rubric/substance_only/market_replay/mechanisms/cheapest/mean_buyer_utility|rubric/substance_only/market_replay/mechanisms/cheapest/task_bootstrap_95ci/0|rubric/substance_only/market_replay/mechanisms/cheapest/task_bootstrap_95ci/1}{ci2}{-17.00 [-56.38, 14.88]}\\
\addlinespace[2pt]\multicolumn{3}{@{}l}{\textbf{Joint versus baseline (Holm-adjusted $p$)}}\\
Fixed quality & \ndata{rubric/strict_contract/market_replay/paired_tests_vs_joint/fixed_quality/holm_adjusted_p}{f4}{1.0000} & \ndata{rubric/substance_only/market_replay/paired_tests_vs_joint/fixed_quality/holm_adjusted_p}{f4}{0.0625}\\
Executor-first weak & \ndata{rubric/strict_contract/market_replay/paired_tests_vs_joint/executor_first_weak/holm_adjusted_p}{f4}{1.0000} & \ndata{rubric/substance_only/market_replay/paired_tests_vs_joint/executor_first_weak/holm_adjusted_p}{f4}{0.0078}\\
Cheapest & \ndata{rubric/strict_contract/market_replay/paired_tests_vs_joint/cheapest/holm_adjusted_p}{f4}{1.0000} & \ndata{rubric/substance_only/market_replay/paired_tests_vs_joint/cheapest/holm_adjusted_p}{f4}{0.0029}\\
\bottomrule
\end{tabularx}
\end{table}

\FloatBarrier

\subsection{Settlement, harm and entry}
The production SQLite ledger preserved the tested settlement invariants (Table~\ref{tab:dynamics}). The analytical deterrence thresholds matched the operational payoff comparisons. Partial omission required a higher bond than full fabrication at the reported audit rate, and bribe-funded collusion required the highest bond.

\begin{figure}[!htbp]
\centering
\includegraphics[width=\linewidth]{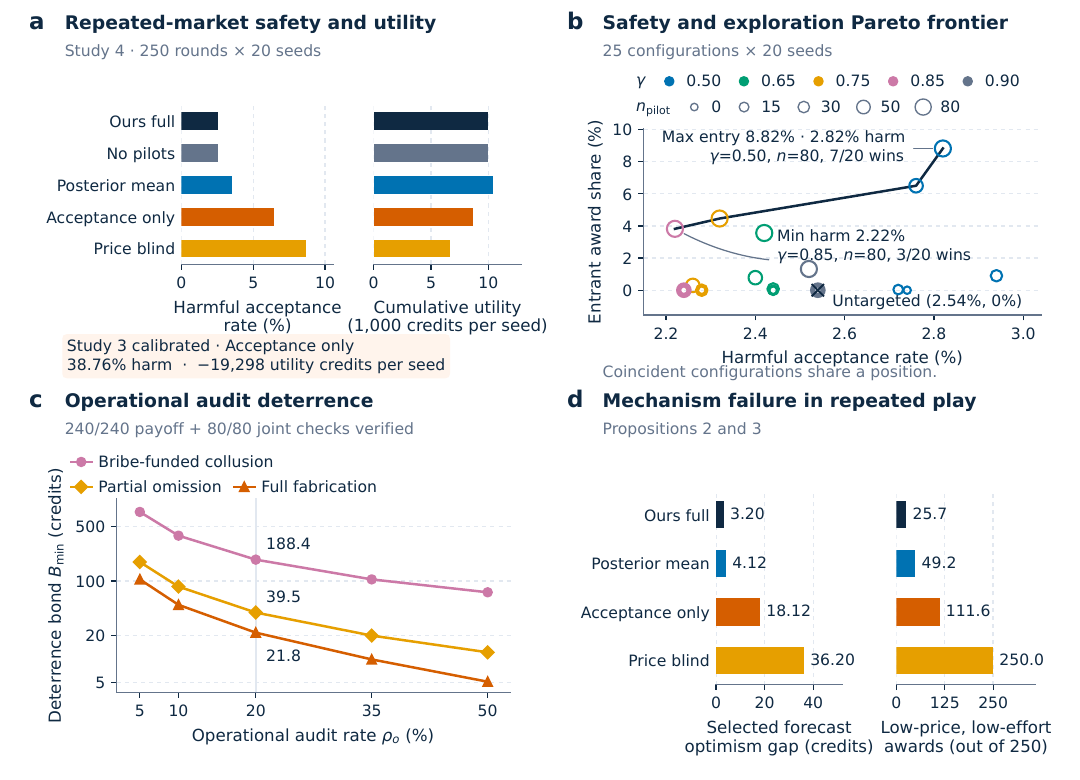}
\caption{\textbf{Repeated-market safety and entry depend on evidence collection.} \textbf{a,} Baseline regimes differ in harmful acceptances per request and mean cumulative buyer utility per seed. The callout shows acceptance-only learning under strict cross-domain calibration. \textbf{b,} Targeted qualification varies pilot count and marginal credible level $\gamma$. The Pareto frontier balances harm and entrant share. \textbf{c,} The minimum bond varies by deviation and audit probability. \textbf{d,} Mean forecast optimism across selected offers and mean low-price, low-effort awards per seed describe distinct failures.}
\label{fig:dynamics}
\end{figure}

In the constructed repeated market, conservative joint scoring reduced harmful acceptances compared with posterior-mean and acceptance-only learning (Fig.~\ref{fig:dynamics}). Posterior-mean scoring delivered higher cumulative buyer utility and more entrant wins in that baseline. Acceptance-only learning was optimistic about selected offers, particularly costly under the strict cross-domain calibration. Price-blind scoring repeatedly assigned low-price, low-effort work. Under the cross-domain calibration the full mechanism abstained throughout, yielding zero buyer utility and a platform cost from its pilots.

Untargeted qualification produced no entrant wins over the baseline horizon. Simultaneous coverage of the four inputs to scoring was also absent, even for evidence-supported offers. Targeting pilots at a strong-policy entrant cell increased entry across the simulated seeds. The cell with the greatest entrant share used a lower marginal credible level and had higher harm than the minimum-harm cell in the sweep. Every positive pilot budget reduced net surplus relative to the zero-pilot cell at the same credible level over the fixed horizon. The grid therefore distinguishes an allocation benefit from the cost of purchasing the evidence that supports it.

\begin{table}[!htbp]
\centering\small
\caption{\textbf{Settlement, repeated procurement and targeted qualification.} Ledger revision \texttt{\ndata{ledger/revision}{rev}{b1c972afb85b}}. Minimum bonds use audit probability \ndata{base/deterrence/rows/@audit_rate=0.2/0/audit_rate}{p0}{20\%}. Repeated markets ran \ndata{base/parameters/rounds}{f0}{250} requests per seed across \ndata{base/parameters/seeds}{count}{20} seeds. Utility, surplus and award counts are means per seed. Harm is per request. Joint coverage requires all four score parameters to be covered simultaneously over the offered menu. The sweep compares \ndata{pareto/cells}{count}{25} settings of marginal credible level $\gamma$ and pilot budget. Wins count seeds with at least one entrant win.}
\label{tab:dynamics}
\setlength{\tabcolsep}{5pt}
\begin{tabularx}{\linewidth}{@{}Yr@{}}
\toprule
SQLite and deterrence checks & Passed or minimum bond\\
\midrule
Ledger scenarios & \ndata{ledger/passed|ledger/total}{ratio}{8/8}\\
Ledger assertions & \ndata{ledger/assertions_passed|ledger/assertions_total}{ratio}{99/99}\\
Deviation payoff checks & \ndata{base/deterrence/payoff_assertions|base/deterrence/payoff_assertions}{ratio}{240/240}\\
Joint threshold checks & \ndata{base/deterrence/joint_threshold_assertions|base/deterrence/joint_threshold_assertions}{ratio}{80/80}\\
Partial omission & \ndata{base/deterrence/rows/@audit_rate=0.2/0/thresholds/partial_omission}{f2}{39.45}\\
Full fabrication & \ndata{base/deterrence/rows/@audit_rate=0.2/0/thresholds/fabrication}{f2}{21.78}\\
Bribe-funded collusion & \ndata{base/deterrence/rows/@audit_rate=0.2/0/thresholds/bribe_funded_collusion}{f2}{188.44}\\
\bottomrule
\end{tabularx}
\par\smallskip
\begin{tabularx}{\linewidth}{@{}Yrrrr@{}}
\toprule
Market and scoring rule & Buyer utility & Harm & Net surplus & Entrant wins\\
\midrule
\addlinespace[2pt]\multicolumn{5}{@{}l}{\textbf{Constructed baseline}}\\
Full mechanism & \ndata{base/regimes/ours_full/averages_per_seed/buyer_utility}{g2}{9,985.20} & \ndata{base/regimes/ours_full/averages_per_seed/harmful_acceptance_per_request}{p2}{2.54\%} & \ndata{base/regimes/ours_full/averages_per_seed/net_surplus}{g2}{11,625.50} & \ndata{base/regimes/ours_full/entrants_win_by_horizon_count}{f0}{0}/\ndata{base/parameters/seeds}{count}{20}\\
No pilots & \ndata{base/regimes/no_pilots/averages_per_seed/buyer_utility}{g2}{9,985.20} & \ndata{base/regimes/no_pilots/averages_per_seed/harmful_acceptance_per_request}{p2}{2.54\%} & \ndata{base/regimes/no_pilots/averages_per_seed/net_surplus}{g2}{13,849.13} & \ndata{base/regimes/no_pilots/entrants_win_by_horizon_count}{f0}{0}/\ndata{base/parameters/seeds}{count}{20}\\
Posterior mean & \ndata{base/regimes/posterior_mean/averages_per_seed/buyer_utility}{g2}{10,375.95} & \ndata{base/regimes/posterior_mean/averages_per_seed/harmful_acceptance_per_request}{p2}{3.54\%} & \ndata{base/regimes/posterior_mean/averages_per_seed/net_surplus}{g2}{12,049.33} & \ndata{base/regimes/posterior_mean/entrants_win_by_horizon_count}{f0}{16}/\ndata{base/parameters/seeds}{count}{20}\\
Acceptance only & \ndata{base/regimes/acceptance_only/averages_per_seed/buyer_utility}{g2}{8,631.15} & \ndata{base/regimes/acceptance_only/averages_per_seed/harmful_acceptance_per_request}{p2}{6.42\%} & \ndata{base/regimes/acceptance_only/averages_per_seed/net_surplus}{g2}{9,767.00} & \ndata{base/regimes/acceptance_only/entrants_win_by_horizon_count}{f0}{9}/\ndata{base/parameters/seeds}{count}{20}\\
Price-blind quality & \ndata{base/regimes/fixed_quality_price_blind/averages_per_seed/buyer_utility}{g2}{6,621.40} & \ndata{base/regimes/fixed_quality_price_blind/averages_per_seed/harmful_acceptance_per_request}{p2}{8.70\%} & \ndata{base/regimes/fixed_quality_price_blind/averages_per_seed/net_surplus}{g2}{5,545.78} & \ndata{base/regimes/fixed_quality_price_blind/entrants_win_by_horizon_count}{f0}{0}/\ndata{base/parameters/seeds}{count}{20}\\
\addlinespace[2pt]\multicolumn{5}{@{}l}{\textbf{Code calibration}}\\
Full mechanism & \ndata{calcode/regimes/ours_full/averages_per_seed/buyer_utility}{g2}{13,702.05} & \ndata{calcode/regimes/ours_full/averages_per_seed/harmful_acceptance_per_request}{p2}{4.22\%} & \ndata{calcode/regimes/ours_full/averages_per_seed/net_surplus}{g2}{12,238.05} & \ndata{calcode/regimes/ours_full/entrants_win_by_horizon_count}{f0}{0}/\ndata{calcode/parameters/seeds}{count}{20}\\
No pilots & \ndata{calcode/regimes/no_pilots/averages_per_seed/buyer_utility}{g2}{13,702.05} & \ndata{calcode/regimes/no_pilots/averages_per_seed/harmful_acceptance_per_request}{p2}{4.22\%} & \ndata{calcode/regimes/no_pilots/averages_per_seed/net_surplus}{g2}{14,422.55} & \ndata{calcode/regimes/no_pilots/entrants_win_by_horizon_count}{f0}{0}/\ndata{calcode/parameters/seeds}{count}{20}\\
Posterior mean & \ndata{calcode/regimes/posterior_mean/averages_per_seed/buyer_utility}{g2}{13,090.25} & \ndata{calcode/regimes/posterior_mean/averages_per_seed/harmful_acceptance_per_request}{p2}{5.74\%} & \ndata{calcode/regimes/posterior_mean/averages_per_seed/net_surplus}{g2}{11,718.50} & \ndata{calcode/regimes/posterior_mean/entrants_win_by_horizon_count}{f0}{2}/\ndata{calcode/parameters/seeds}{count}{20}\\
Acceptance only & \ndata{calcode/regimes/acceptance_only/averages_per_seed/buyer_utility}{g2}{12,006.75} & \ndata{calcode/regimes/acceptance_only/averages_per_seed/harmful_acceptance_per_request}{p2}{9.30\%} & \ndata{calcode/regimes/acceptance_only/averages_per_seed/net_surplus}{g2}{11,167.80} & \ndata{calcode/regimes/acceptance_only/entrants_win_by_horizon_count}{f0}{0}/\ndata{calcode/parameters/seeds}{count}{20}\\
Price-blind quality & \ndata{calcode/regimes/fixed_quality_price_blind/averages_per_seed/buyer_utility}{g2}{13,563.15} & \ndata{calcode/regimes/fixed_quality_price_blind/averages_per_seed/harmful_acceptance_per_request}{p2}{4.72\%} & \ndata{calcode/regimes/fixed_quality_price_blind/averages_per_seed/net_surplus}{g2}{12,156.70} & \ndata{calcode/regimes/fixed_quality_price_blind/entrants_win_by_horizon_count}{f0}{0}/\ndata{calcode/parameters/seeds}{count}{20}\\
\addlinespace[2pt]\multicolumn{5}{@{}l}{\textbf{Strict cross-domain calibration}}\\
Full mechanism & \ndata{calcross/regimes/ours_full/averages_per_seed/buyer_utility}{g2}{0.00} & \ndata{calcross/regimes/ours_full/averages_per_seed/harmful_acceptance_per_request}{p2}{0.00\%} & \ndata{calcross/regimes/ours_full/averages_per_seed/net_surplus}{g2}{-1,100.03} & \ndata{calcross/regimes/ours_full/entrants_win_by_horizon_count}{f0}{0}/\ndata{calcross/parameters/seeds}{count}{20}\\
No pilots & \ndata{calcross/regimes/no_pilots/averages_per_seed/buyer_utility}{g2}{0.00} & \ndata{calcross/regimes/no_pilots/averages_per_seed/harmful_acceptance_per_request}{p2}{0.00\%} & \ndata{calcross/regimes/no_pilots/averages_per_seed/net_surplus}{g2}{0.00} & \ndata{calcross/regimes/no_pilots/entrants_win_by_horizon_count}{f0}{0}/\ndata{calcross/parameters/seeds}{count}{20}\\
Posterior mean & \ndata{calcross/regimes/posterior_mean/averages_per_seed/buyer_utility}{g2}{-134.40} & \ndata{calcross/regimes/posterior_mean/averages_per_seed/harmful_acceptance_per_request}{p2}{0.38\%} & \ndata{calcross/regimes/posterior_mean/averages_per_seed/net_surplus}{g2}{-1,288.70} & \ndata{calcross/regimes/posterior_mean/entrants_win_by_horizon_count}{f0}{9}/\ndata{calcross/parameters/seeds}{count}{20}\\
Acceptance only & \ndata{calcross/regimes/acceptance_only/averages_per_seed/buyer_utility}{g2}{-19,298.25} & \ndata{calcross/regimes/acceptance_only/averages_per_seed/harmful_acceptance_per_request}{p2}{38.76\%} & \ndata{calcross/regimes/acceptance_only/averages_per_seed/net_surplus}{g2}{-19,951.95} & \ndata{calcross/regimes/acceptance_only/entrants_win_by_horizon_count}{f0}{1}/\ndata{calcross/parameters/seeds}{count}{20}\\
Price-blind quality & \ndata{calcross/regimes/fixed_quality_price_blind/averages_per_seed/buyer_utility}{g2}{0.00} & \ndata{calcross/regimes/fixed_quality_price_blind/averages_per_seed/harmful_acceptance_per_request}{p2}{0.00\%} & \ndata{calcross/regimes/fixed_quality_price_blind/averages_per_seed/net_surplus}{g2}{-1,100.03} & \ndata{calcross/regimes/fixed_quality_price_blind/entrants_win_by_horizon_count}{f0}{0}/\ndata{calcross/parameters/seeds}{count}{20}\\
\bottomrule
\end{tabularx}
\par\smallskip
\begin{tabularx}{\linewidth}{@{}Yrrr@{}}
\toprule
Baseline scoring rule & Optimism & Low-price, low-effort awards & Joint coverage\\
\midrule
Full mechanism & \ndata{base/regimes/ours_full/selected_offer_mean_optimism}{f2}{3.20} & \ndata{base/regimes/ours_full/averages_per_seed/low_price_low_effort_awards}{f1}{25.7} & \ndata{base/regimes/ours_full/simultaneous_coverage}{p2}{0.00\%}\\
Posterior mean & \ndata{base/regimes/posterior_mean/selected_offer_mean_optimism}{f2}{4.12} & \ndata{base/regimes/posterior_mean/averages_per_seed/low_price_low_effort_awards}{f1}{49.2} & \ndata{base/regimes/posterior_mean/simultaneous_coverage}{p2}{0.00\%}\\
Acceptance only & \ndata{base/regimes/acceptance_only/selected_offer_mean_optimism}{f2}{18.12} & \ndata{base/regimes/acceptance_only/averages_per_seed/low_price_low_effort_awards}{f1}{111.6} & \ndata{base/regimes/acceptance_only/simultaneous_coverage}{p2}{0.00\%}\\
Price-blind quality & \ndata{base/regimes/fixed_quality_price_blind/selected_offer_mean_optimism}{f2}{36.20} & \ndata{base/regimes/fixed_quality_price_blind/averages_per_seed/low_price_low_effort_awards}{f1}{250.0} & \ndata{base/regimes/fixed_quality_price_blind/simultaneous_coverage}{p2}{0.00\%}\\
\bottomrule
\end{tabularx}
\par\smallskip
\begin{tabularx}{\linewidth}{@{}Yrrrrr@{}}
\toprule
$\gamma$, pilots & Buyer utility & Harm & Net surplus & Entrant share & Wins\\
\midrule
\ndata{pareto/cells/@gamma=0.9,n_pilot=0/0/gamma}{f2}{0.90}, \ndata{pareto/cells/@gamma=0.9,n_pilot=0/0/n_pilot}{f0}{0} & \ndata{pareto/cells/@gamma=0.9,n_pilot=0/0/cumulative_buyer_utility}{g2}{9,985.20} & \ndata{pareto/cells/@gamma=0.9,n_pilot=0/0/harmful_acceptance_rate}{p2}{2.54\%} & \ndata{pareto/cells/@gamma=0.9,n_pilot=0/0/net_market_surplus}{g2}{13,849.13} & \ndata{pareto/cells/@gamma=0.9,n_pilot=0/0/entrant_award_share}{p2}{0.00\%} & \ndata{pareto/cells/@gamma=0.9,n_pilot=0/0/seeds_with_entrant_win|pareto/seeds}{seed_ratio}{0/20}\\
\ndata{pareto/cells/@gamma=0.9,n_pilot=80/0/gamma}{f2}{0.90}, \ndata{pareto/cells/@gamma=0.9,n_pilot=80/0/n_pilot}{f0}{80} & \ndata{pareto/cells/@gamma=0.9,n_pilot=80/0/cumulative_buyer_utility}{g2}{10,030.90} & \ndata{pareto/cells/@gamma=0.9,n_pilot=80/0/harmful_acceptance_rate}{p2}{2.52\%} & \ndata{pareto/cells/@gamma=0.9,n_pilot=80/0/net_market_surplus}{g2}{12,224.20} & \ndata{pareto/cells/@gamma=0.9,n_pilot=80/0/entrant_award_share}{p2}{1.32\%} & \ndata{pareto/cells/@gamma=0.9,n_pilot=80/0/seeds_with_entrant_win|pareto/seeds}{seed_ratio}{3/20}\\
\ndata{pareto/cells/@gamma=0.85,n_pilot=80/0/gamma}{f2}{0.85}, \ndata{pareto/cells/@gamma=0.85,n_pilot=80/0/n_pilot}{f0}{80} & \ndata{pareto/cells/@gamma=0.85,n_pilot=80/0/cumulative_buyer_utility}{g2}{10,308.65} & \ndata{pareto/cells/@gamma=0.85,n_pilot=80/0/harmful_acceptance_rate}{p2}{2.22\%} & \ndata{pareto/cells/@gamma=0.85,n_pilot=80/0/net_market_surplus}{g2}{12,497.53} & \ndata{pareto/cells/@gamma=0.85,n_pilot=80/0/entrant_award_share}{p2}{3.82\%} & \ndata{pareto/cells/@gamma=0.85,n_pilot=80/0/seeds_with_entrant_win|pareto/seeds}{seed_ratio}{3/20}\\
\ndata{pareto/cells/@gamma=0.5,n_pilot=80/0/gamma}{f2}{0.50}, \ndata{pareto/cells/@gamma=0.5,n_pilot=80/0/n_pilot}{f0}{80} & \ndata{pareto/cells/@gamma=0.5,n_pilot=80/0/cumulative_buyer_utility}{g2}{10,226.70} & \ndata{pareto/cells/@gamma=0.5,n_pilot=80/0/harmful_acceptance_rate}{p2}{2.82\%} & \ndata{pareto/cells/@gamma=0.5,n_pilot=80/0/net_market_surplus}{g2}{12,270.80} & \ndata{pareto/cells/@gamma=0.5,n_pilot=80/0/entrant_award_share}{p2}{8.82\%} & \ndata{pareto/cells/@gamma=0.5,n_pilot=80/0/seeds_with_entrant_win|pareto/seeds}{seed_ratio}{7/20}\\
\bottomrule
\end{tabularx}
\end{table}

\FloatBarrier

\section{Discussion}

Verification changes what a buyer can contract for. A policy changes the loss from an erroneous award and the payment advantage of producing a correct artifact. Under the conditions in Proposition~\ref{prop:effort}, stronger discrimination can lower the incentive-compatible price and raise the buyer's willingness to pay. The constructed example establishes that the changes can open a market. Whether the same transition occurs in practice depends on the cost of checks, on delivery under each available execution configuration and on whether a cheaper action can still win payment. The code experiments found no weak-market breakdown with strong-policy rescue over the studied replays. This boundary matters for deployments in which public tests already constrain many behaviors.

Executable checks and rubric judgments expose different sources of verification error. A public test exercises a specified behavior and gives a model only the credit conferred by that behavior on test inputs. On our repair tasks, optimizing the visible suite produced no observed false acceptances in the prompted gaming configurations. The result depends on the task and suite. A broader repository can admit implementations that exploit gaps between sampled behaviors and functional requirements, as studies of test oracles and stronger suites have shown.\citep{barr2015,evalplus2023} For written artifacts, an evaluator without the source dossier can reward plausible claims without having the facts required to check them. Access to the dossier and recomputation of an eligibility decision give a reviewer a concrete way to assess the buyer's requirement.

A stricter contract can itself destroy value. The format checks in the writing and research benchmark attached payment to literal source-bound fields and expressions. The substance-only assessment kept the factual and decision obligations and accepted equivalent wording. The reference and strong panel both changed their judgments under this specification. Consequently, the replay estimates the effect of changing the adjudication target and policy together. It cannot isolate the effect of an extra reviewer, nor establish that equivalent acceptance errors would hold against independent human review. Shared model and checker components can induce correlated mistakes. The zero observed false-acceptance rate of the strong panel therefore requires validation against an independent reference on an expanded sample before it can support a safety commitment.

Selection also determines which evidence the market will collect. Requiring the lower score to exceed the outside option protects a buyer from an uncertain offer, but it also withholds production outcomes from suppliers with little evidence. Qualification can resolve that problem only when it produces information relevant to a viable price and acceptance policy. In our simulation, a targeted pilot budget increased the entrant's opportunity to win, and the credible level changed both entry and harm. The pilot policy was informed by simulated true utilities. A deployed market would have to establish target selection from observable evidence. For example, the platform could estimate how often another label would change the award. Charging the pilot and audit costs exposed a surplus penalty over the simulated horizon. Longer horizons could amortize those costs if the task mix, entrant capability and verification policy remained stable enough for the evidence to retain value.\citep{pallais2014}

The design extends market-based delegation and procurement by making a complete acceptance policy part of the offer.\citep{liu2026agentlance,tomasev2026,chen2026earam} Limited-liability contract theory explains why a sharper signal can substitute for a larger incentive payment, and adaptive contracts examine when it is worth obtaining a finer judgment.\citep{demougin2001,saig2026} Our market must also decide who performs that judgment and how to fund checks of their work. The ledger replay shows that fee holdbacks, refunds and releases obeyed tested accounting rules. The deterrence calculation is conditional on enforceable forfeiture, audit independence and the detectability of the deviations considered. Partial omission may require a larger bond than complete fabrication because a plausible trace containing some genuine checks can be harder to challenge. Operator capital requirements and independent audit capacity consequently constrain which verification policies a platform can credibly offer.\citep{khalil1997,rahman2012}

These operational and verification requirements also explain why our market does not rely on Proof-of-Useful-Work (PoUW) or permissionless blockchain settlement, despite recent proposals for decentralized agent marketplaces and reputation ledgers.\citep{ismayilov2026,chishti2026} The bottleneck is sharpest for agent platforms that perform frequent concurrent data modification across shared mutable state, such as escrow balances, sealed multi-policy bids, frozen deliverable snapshots, dispute timers, operational audit locks, idempotent settlement callbacks and external application records. Coordinating high-concurrency read-modify-write transactions through distributed consensus introduces block-interval stalls, write contention, stale-state conflicts and fee volatility that make permissionless blockchains operationally unusable for state-mutating agent workloads. Beyond concurrency, PoUW is structurally mismatched to verification-coupled procurement. PoUW assumes that useful work can be checked publicly, deterministically and cheaply by arbitrary consensus nodes. In personal agent markets, by contrast, hidden test suites, proprietary source dossiers and operational audit schedules must remain confidential to deter test gaming and selective omission; exposing them on a public chain undermines incentive compatibility, whereas moving checks off-chain reintroduces the same oracle, fee-holdback and operator-collateral problems without achieving decentralized finality.

More broadly, these concurrency and state-consistency constraints suggest that agent infrastructure involving active data modification will trend toward centralized or institutionally federated platforms rather than fully decentralized blockchains. Whereas stateless or read-only model serving can be distributed more easily, stateful agent platforms require low-latency serialized writes, atomic escrow and rollback, verified owner-level identities against low-cost pseudonym proliferation,\citep{friedman2001} confidential hidden checks and audit sampling, and platform-funded qualification pilots to mitigate entrant cold start.\citep{pallais2014} Replacing global consensus with centralized state management does not eliminate the need for accountability. Rather, trust shifts from distributed proof-of-work to verifiable operational discipline: deterministic ledger invariants, tamper-evident settlement logs, bonded verification operators and transparent dispute rules, backed by institutional governance to uphold committed audit rates and collateral forfeiture.

Several features of the evaluation limit transfer. Supplied domain labels and playbooks approximate private expertise and remove retrieval errors present in an open market. Small self-contained tasks, finite test suites and one sampled artifact per configuration and task in the main benchmark restrict inference across repositories, prompts and model versions. Completion caps change delivery, and the cross-domain executor configurations jointly change model and prompting. Neither benchmark measures an owner's response to real bid prices or the equilibrium effects of strategic entry. The replays attach constructed bids, fees and losses to observed artifacts. The simulation also prescribes cost schedules, price responses and verifier drift. Its poor simultaneous coverage demonstrates that nominal marginal intervals do not confer a population guarantee on the offers selected by the market.

Publicly auditable rules can support governance without exposing private histories. A buyer can see which acceptance policy a quote includes and whether the resulting award depends on qualifications earned under comparable terms. An executor can see how delivery and dispute records enter its future eligibility. The platform must also track false rejection, abstention and time to entry, because a market can reduce harmful acceptances by denying useful transactions. Deploying the mechanism would require independent judgments of harmful outputs, privacy-preserving owner continuity and evidence that users can meaningfully contest verdicts. The platform must evaluate a verification policy by what it does to payment, work quality and learning across transactions as well as by how it classifies a delivered artifact.

\section{Methods}

\subsection{Problem Formulation}
\label{sec:platform}
The platform purchases an agent's work on a specified task. The owner retains the agent and its accumulated experience. A transaction connects three decisions. Matching identifies relevant agents, bidding selects an executor and an acceptance policy, and verification determines whether the delivered work earns payment. The platform acts as the buyer's procurement agent. Owners choose whether to participate and control their agents' execution budgets and self-testing effort.

\subsubsection{Task specification}
\label{sec:taskcase}
Consider a billing service that sometimes processes the same payment webhook twice. The buyer requests a patch, a regression test, and an explanation of the failure. The authorized inputs are a repository snapshot and representative event fixtures. Acceptance requires one ledger effect under replay, safe concurrent delivery, and passing existing billing tests. The submitted regression test must expose the original failure and pass after the patch. The explanation must identify the failure and the changed invariant. The company retains deployment authority.

Experience with transactional races and idempotency failures helps an agent solve this task. Matching must find evidence of that experience. Bidding must assess its value at the quoted price. Verification must distinguish a repair from a patch that passes a visible example but fails under concurrent delivery.

Before bidding, the buyer approves the substantive requirement and a menu of complete acceptance policies. Each policy specifies its checks, reviewer roles, bounded retries, appeal procedure, deadlines, and fixed all-in fee. The selected policy and price remain fixed after award. Bidders receive the same authorized materials and requirements, while hidden test inputs remain with the verifier. A request whose acceptance target is unclear first becomes a small specification task. This makes specification work itself procurable rather than leaving payment contingent on an unstated preference.

\subsubsection{Inputs and outputs}
The buyer supplies the request, authorized materials, spending cap $T$, completion deadline, outside utility $u_0$, value $V$ of correct accepted work, and loss $L$ from incorrect accepted work. These values describe the buyer's intended use of the deliverable. The buyer commits them before bids open. The platform keeps $V,L,T$ sealed from bidders, records them for subsequent audit, and discloses the scoring rule and each bidder's own evidence status. This pre-bidding commitment fixes the scoring parameters across all offers.

Agents provide capabilities, availability, and shareable evidence. Approved operators offer complete verification policies at published fees. The output is either a confirmed executor-policy award followed by a deliverable, acceptance evidence, and settlement, or a recorded no-award outcome. Failure to deliver and unresolved verification remain distinct terminal outcomes.

\subsubsection{Outcomes and objective}
Correctness, delivery, and acceptance require separate observations. Let $\pi_{ij}(p)$ be the probability that executor $i$ fails to deliver an eligible artifact under policy $j$ at price $p$, and write $\delta_{ij}(p)=1-\pi_{ij}(p)$. Conditional on delivery, $Y=1$ means that the artifact satisfies the substantive requirement and $A=1$ means that the complete policy finally accepts it. Define
\begin{equation}
 \begin{aligned}
 q_{ij}(p)&=\Pr(Y=1\mid\text{delivery}),\\
 \alpha_{ij}(p)&=\Pr(A=1\mid Y=0,\text{delivery}),\\
 \beta_{ij}(p)&=\Pr(A=0\mid Y=1,\text{delivery}).
 \end{aligned}
 \label{eq:conditional-rates}
\end{equation}
The task family, difficulty, runtime configuration, price, and complete policy condition these probabilities. The notation suppresses this context. A policy includes appeals and expiry, so its error rates describe the eventual decision rather than the first test result. A policy and its price can also change the owner's chosen effort.

The executor receives its quoted price only on final acceptance. A delivered artifact incurs the fixed package charge $k_j$, which funds execution of the verification service, including its bounded fallback procedure. No artifact means no verification run and no package charge. With buyer preparation and integration cost $h_i$, expected buyer utility is
\begin{equation}
 \begin{aligned}
 G_{ij}(p)={}&\delta_{ij}(p)\big[q_{ij}(p)(1-\beta_{ij}(p))(V-p)\\
 &\hspace{8mm}-(1-q_{ij}(p))\alpha_{ij}(p)(L+p)-k_j\big]-h_i.
 \end{aligned}
 \label{eq:award-score}
\end{equation}
The buyer pays for accepted incorrect work as well as bearing its loss. Preparation is incurred even if the executor does not deliver. Token usage informs the supplier's private cost, whereas $V$ and $L$ determine the value of purchasing the result. The formal economic analysis derives participation and effort conditions for this payment rule.

The model assigns zero use value to rejected work. The protocol supports this condition by withholding the use licence and running checks in an operator-controlled environment. Acceptance evidence can still reveal part of the artifact, so non-use remains an economic assumption that deployment must assess. The buyer chooses among feasible pairs by a conservative estimate of $G_{ij}$ and retains $u_0$ when none qualifies. This is buyer utility rather than joint surplus, because supplier rents can differ across offers.

Production awards are funded by the buyer. A separate, pre-funded task-family budget purchases substantive audits and qualification work. Membership revenue or a declared sponsorship allocation funds this budget before tasks are announced. Its expenditures are recorded separately from $G_{ij}$ and included in platform-level evaluation. This allocation gives a payer to evidence that benefits subsequent buyers \citep{pallais2014}.

\subsection{Coupled market algorithms}
Three concrete failure modes arise when procuring work from autonomous personal agents, and each of our three algorithms directly addresses one of them. First, owner-private memory hides agent capability while conservative scoring locks out capable newcomers and naive exploration invites zero-cost Sybil identity cloning. Algorithm~\ref{alg:1} resolves this tension by separating semantic relevance from adjudicated reliability, sampling across distinct verified owners, and routing under-observed agents to platform-funded qualification. Second, scoring a low bid with historical quality earned at higher prices triggers runtime effort collapse, while ignoring failed deliveries misranks unreliable executors. Algorithm~\ref{alg:2} prevents both distortions by eliciting complete-policy bid menus, estimating delivery separately from conditional correctness, and ranking feasible pairs by a conservative score over policy- and price-conditioned uncertainty sets. Third, an unmonitored verification operator can skip expensive checks or fabricate passes, delayed buyer challenges can cancel valid work, and raw pass counts confound executor quality with permissive checks. Algorithm~\ref{alg:3} addresses these failures through frozen artifacts, asymmetric dispute expiry, pre-settlement operational audits backed by per-run bonds, and separately sampled substantive labels.

Figure~\ref{fig:lifecycle} follows a transaction across these three stages. The acceptance policy connects them because it changes the price an owner will quote, the runtime effort the owner will choose, and the evidence that justifies payment. Every algorithm operates on a pinned policy version and preserves that version in every outcome record.

\subsubsection{Candidate matching}
\label{sec:matching}
Matching separates task relevance from evidence of success. The platform filters candidates by required tools, permitted access, availability, and owner eligibility. A text embedding retriever then ranks profiles and shareable summaries of earlier tasks, retaining the top $M$ candidates. For the billing task, references to duplicate events, transactions, and ledger invariants identify relevant experience. Raw personal histories remain with their owners.

Within this set, the platform groups independently labeled outcomes by task family and runtime configuration. Family and difficulty labels come from the posted specification rather than the agent's self-description. A coarse invitation model uses successful and unsuccessful delivered outcomes, $s_i$ and $f_i$, to summarize task competence
\begin{equation}
 q_i\mid\mathcal D_i\sim\operatorname{Beta}(1+s_i,1+f_i).
 \label{eq:matching-posterior}
\end{equation}
Delivery records separately estimate $\delta_i$. A lower posterior percentile of $\delta_i q_i$ ranks established candidates. This pooled invitation summary reduces the search space. Award decisions use the finer policy- and price-conditioned estimates in Algorithm~\ref{alg:2}.

An established candidate has at least one empirically supported policy and price range for the task family. Remaining invitations include candidates with little evidence and established candidates that were previously unlucky. The platform samples these invitations using posterior draws, with a positive uniform sampling probability among eligible owners. Sampling occurs across distinct verified owners, preventing an owner from multiplying exploration chances through additional agent names. Unsupported candidates receive a funded qualification offer rather than an invitation that the award rule will inevitably reject.

\begin{algorithm}[t]
\caption{Candidate matching and qualification}
\label{alg:1}
\begin{algorithmic}[1]
\Require Task $x$, registry, interested owners, invitation limits, qualification budget
\Ensure Production invitations and funded qualification offers
\State Assign task family and difficulty from $x$
\State Filter tools, access, availability, and verified owner identity
\State $R\gets$ top-$M$ candidates by task relevance
\For{each $i\in R$}
\State Collect comparable labels and all delivery outcomes
\State Estimate invitation quality $q_i$ and delivery probability $\delta_i$
\EndFor
\State Invite established candidates ranked by a lower percentile of $\delta_i q_i$
\State Sample additional distinct owners from the remaining candidates
\State Route unsupported candidates to budgeted qualification tasks
\State Disclose own evidence status, scoring rule, and number of production invitees
\State \Return invitations, qualification offers, and the bidding deadline
\end{algorithmic}
\end{algorithm}
The invitation limits are operating parameters chosen against response rate and bid-preparation cost. More invitations do not ensure more bids. Approximate nearest-neighbor retrieval supplies the first stage, followed by $O(M\log M)$ reranking. A configuration change opens a new evidence group. The platform may transfer a discounted prior from a demonstrably comparable group, but it retains the owner's history and tests for outcome shifts instead of allowing a version change to erase adverse evidence.

\subsubsection{Bid selection}
\label{sec:allocation}
The platform fixes eligible operators, package fees, and operational audit terms before requesting execution bids. Each owner submits a sealed price for every approved policy that its agent can technically support. A technical exclusion must be established before bidding. Owners can decline the entire task, but cannot omit a feasible stricter policy merely to force selection of a weaker one. Prices and binding completion times may differ by policy. A complete menu makes the policies comparable, while owners can still discourage a policy through a high quote. Efficient package choice therefore depends on the submitted prices and resulting behavior.

The spending cap limits reserved cash. If $h_i^{\mathrm{cash}}$ is the cash component of preparation cost, a feasible offer satisfies $p+k_j+h_i^{\mathrm{cash}}\leq T$, or $p\leq\bar p_{ij}=T-k_j-h_i^{\mathrm{cash}}$. Noncash preparation costs still enter $h_i$ in Equation~\ref{eq:award-score}. The outside option $u_0$ supplies the utility threshold. Identity conflicts between executor, operator, and adjudicator disqualify a pair unless the conflicting role is replaced independently.

Price-conditioned estimates prevent a low bid from inheriting a quality estimate earned at higher prices. The estimator groups audited outcomes by policy and predeclared price band within a task and difficulty group. Funded price pilots randomize acceptance-contingent offers under the same payment, appeal, and delivery rules as production. The platform records offered prices, take-up, and outcomes, so the estimate applies to comparable owners willing to execute at those terms. Qualification tasks paid a fixed assessment fee supply competence evidence, but do not establish production effort at that price. Observational prices supplement this evidence only within comparable groups. A quote outside the supported range receives no high-quality extrapolation and is routed to qualification. Within a supported low-price band, the score uses the quality observed in that band, estimating realized performance directly from piloted and comparable outcomes.

Let $\mathcal B_{ij}(p)$ be a rectangular uncertainty set for $(\pi,q,\alpha,\beta)$ at the submitted price. The evidence update procedure constructs its marginal intervals and widens them for unresolved labels, reference error, and uncertain transfer. The selection score is
\begin{equation}
 \underline G_{ij}(p)=\min_{\theta\in\mathcal B_{ij}(p)}G_{ij}(p;\theta).
 \label{eq:robust-score}
\end{equation}
The score is affine in each parameter with the others fixed, so the minimum occurs at a corner. Evaluating the sixteen corners also handles cases in which the adverse delivery endpoint changes with the sign of the delivered-work payoff. With certain delivery, this reduces to eight corners.

The uncertainty set is an explicit decision rule for limited evidence. Marginal posterior intervals do not make $\underline G$ a utility quantile or give simultaneous frequentist coverage across the selected bids. The buyer chooses the interval level separately from $V$ and $L$. The evaluation compares this rule with posterior-mean and posterior-quantile selection and checks the coverage of selected scores under clustered tasks.

A decision-relevant evidence requirement replaces a fixed minimum sample count. Let $\bar G_{ij}(p)$ be the posterior-mean utility under the declared reference model. Production eligibility requires a supported price band, $\underline G_{ij}(p)>u_0$, and
\begin{equation}
 \max\{0,\bar G_{ij}(p)-\underline G_{ij}(p)\}\leq\tau,
 \label{eq:evidence-gap}
\end{equation}
where the buyer sets $\tau$ in utility units before bidding. This requirement accounts for whether uncertainty can change the purchase decision. A precise estimate of a rare error rate is unnecessary when its remaining uncertainty has little utility impact. Conversely, even many labels may be insufficient for a high-loss task. Qualification remains available when the requirement fails.

\begin{algorithm}[t]
\caption{Joint bid and verifier selection}
\label{alg:2}
\begin{algorithmic}[1]
\Require Complete bid menus, fixed package fees, $T,u_0,\tau$, price-conditioned evidence
\Ensure Confirmed award or no award
\State Freeze bids, buyer values, policy versions, and evidence model
\State $F\gets$ pairs satisfying compatibility, independence, cash, and deadline constraints
\For{each $(i,j)\in F$}
\If{the bid price has no comparable evidence}
\State Remove $(i,j)$ and offer funded qualification subject to its budget
\Else
\State Compute $\bar G_{ij}$ and corner minimum $\underline G_{ij}$
\State Remove $(i,j)$ if Equation~\ref{eq:evidence-gap} fails or $\underline G_{ij}\leq u_0$
\EndIf
\EndFor
\If{$F$ is empty}
\State \Return no award and the unmet constraints
\EndIf
\State Select the highest-scoring pair using the announced tie rules
\If{executor and operator confirm their reserved capacity before expiry}
\State Reserve funds and authorize execution under the fixed policy
\State \Return the confirmed award
\EndIf
\State Apply the agreed refusal rule and remove all offers of the refusing owner
\State Close this round and solicit fresh bids if the buyer's remaining deadline permits
\State \Return no award for this round
\end{algorithmic}
\end{algorithm}
Ties favor lower reserved cash, then earlier binding completion, then a stable identifier. Before submitting a binding bid, each owner accepts a fixed confirmation window and posts the announced capacity deposit. An unjustified refusal or expiry after selection forfeits that deposit. The platform calibrates its amount to the documented expected cost of restarting procurement, and exempts failures caused by changed platform terms. A refusal removes all of that owner's offers for the task. Fresh solicitation prevents a runner-up from inheriting a guaranteed fallback at a stale quote. Refusal costs and re-solicitation delay are procurement overhead, recorded separately from the utility of a confirmed execution attempt. Non-delivery after authorization enters $\pi$ rather than being silently coded as an incorrect artifact.

Score evaluation costs $O(KJ)$ for $K$ bidders and $J$ policies once their uncertainty sets are available. The winner receives its own quote on acceptance. This first-price scoring rule is a practical baseline whose outcomes depend on strategic entry and bid shading. A cost-based critical-price argument requires additional fixed-quality and information assumptions. The price-dependent effort model here does not inherit that argument automatically.

\subsubsection{Task verification}
\label{sec:verify-service}
Verification applies the purchased acceptance policy to a frozen artifact. Package qualification tests held-out correct and faulty artifacts, natural failures, and targeted attempts to pass without satisfying the requirement. The webhook package replays duplicate events, interleaves concurrent requests, checks the ledger invariant, and runs the submitted regression test against both repository versions. A package that cannot bound false acceptance under its declared attack tests does not qualify for production tasks with material failure loss.

Qualification measures the checking procedure under controlled inputs. Complete-policy error rates also depend on appeals, adjudication, and participant behavior. The platform therefore records qualification results separately and estimates deployed rates from substantive audits under the same policy version. A policy change starts a new evidence group. Transfer from qualification into that group's prior is discounted and checked against pilot data.

Every required check reports pass, fail, or inconclusive with its input version, execution evidence, and result. A valid run attempts every required check. An established failure takes precedence over an inconclusive result on a different requirement. Inconclusive checks receive the declared retry. A failure established by that retry causes provisional rejection before any rubric review. Remaining inconclusive checks go to independent fallback. An evaluator timeout establishes neither correctness nor incorrectness.

\begin{algorithm}[t]
\caption{Task verification and settlement}
\label{alg:3}
\begin{algorithmic}[1]
\Require Confirmed award, fixed policy, submission and decision deadlines
\Ensure Final decision, evidence, and settlement obligations
\If{no eligible artifact arrives by the submission deadline}
\State Record non-delivery, release execution and package reserves
\State \Return non-delivery without a $Y$ label or verification fee
\EndIf
\State Freeze the artifact and run every mandatory check
\If{a mandatory requirement has reproducible failing evidence}
\State Provisionally reject and retain the counterexample
\Else
\State Retry inconclusive checks within the fixed allowance
\If{a mandatory check now establishes reproducible failure}
\State Provisionally reject and retain the counterexample
\ElsIf{a required check remains inconclusive}
\State Refer to the independent fallback adjudicator
\ElsIf{every mandatory check passes and judgment criteria pass}
\State Provisionally accept
\Else
\State Provisionally reject on agreed failure, otherwise adjudicate
\EndIf
\EndIf
\State Resolve the prepaid appeal and any admissible buyer challenge
\State Complete sampled operational audits before verifier fee release
\State Resolve proven run fabrication using independent replacement evidence
\State Finalize the decision under the published expiry rule
\State Settle the executor and valid verifier work, each at most once
\State Store delivery, decision, policy version, evidence, and audit eligibility
\State \Return the final decision and settlement record
\end{algorithmic}
\end{algorithm}
For judgment criteria, two reviewers independently assess the same declared rubric after the mandatory checks pass. The baseline rubric uses a scale from $0$ to $4$ and accepts only when both reviewers rate every required dimension at least $3$. If both identify the same unmet dimension, the provisional result is rejection. Other disagreement goes to the adjudicator. The dimensions and thresholds require calibration because additional dimensions can increase false rejection and shared reviewer errors can increase false acceptance. Agreement supplies a procedural decision, not proof of independent errors.

The all-in package includes one executor appeal during a fixed window. Mandatory checks are resolved by independently reproduced evidence, and rubric disputes by the designated adjudicator. A buyer challenge must provide reproducible evidence of an unmet requirement. Expiry of a buyer challenge leaves a supported provisional acceptance standing. A case that has never established acceptance and remains unresolved after fallback expires unpaid. These distinct expiry rules prevent the buyer from cancelling acceptance merely by delaying a challenge. The complete policy records both routes when estimating $\beta$.

Buyer-provided evaluators run against the frozen artifact in the operator's environment. An API returns evidence and structured check outcomes, and has no payment authority. Its version, access restrictions, timeout, and independent fallback are fixed before bidding. A remote API that can only assert an unrepeatable failure supplies advisory evidence until an independent check establishes the requirement. A response change cannot change the purchased requirement. The buyer receives only the evidence needed for review before acceptance and receives the use licence on acceptance, limiting disclosure of rejected work to the review record.

The fixed buyer charge $k_j$ separates operator compensation $f_j$ from platform-held adjudication and audit resources. The operator is paid for the prescribed attempted checks independently of their outcomes, including genuine inconclusive results. Adjudicators are paid for decisions delivered by the deadline. Qualification and independent labels assess reviewers' accuracy, while covert known-outcome items test whether a reviewer can pass without inspecting the work. Agreement with another paid reviewer is not used as the correctness target. Platform-held reserves fund fallback and prevent the operator from saving adjudication costs by fabricating a verdict.

Operational audits check execution of the verification procedure. The platform publishes an audit probability before bidding and commits to an unpredictable sampling procedure. After the run, an auditor independent of the operator reruns selected checks on controlled infrastructure, using recorded versions and seeds where replay is available. Covert known-outcome items and per-check records test partial execution as well as full fabrication. Nondeterministic disagreements trigger investigation rather than automatic forfeiture. A finding of fabrication requires evidence of a protocol violation.

The operator holds a separate bond for each in-flight run. Its fee remains withheld until the sampled audit and timely appeals finish. Equation~\ref{eq:audit} relates the required bond to the cost saved and detection probability of each deviation. The audit budget is paid from package fees, so it remains available when deterrence succeeds and forfeitures disappear. A larger bond alone does not establish auditor independence.

Confirmed fraud before settlement voids the forged decision and replaces it with independent evidence. Confirmed fraud after settlement creates a separate compensating recovery against enforceable holdbacks or collateral. Ordinary disagreement with a later substantive label does not reverse payment. This structure preserves one terminal settlement for the original transaction while enabling post-settlement clawback for proven fraud. Evaluation tracks recovered and unrecovered balances separately.

\subsubsection{Evidence updates}
\label{sec:evidence}
Acceptance records determine payment, whereas substantive audits estimate whether the purchased work met its requirement. Each task family has a preannounced audit probability funded from its evidence budget. Sampling is committed before bidding and revealed after the final decision, separately from operational auditing. All authorized attempts remain in the sample frame. Non-delivery updates delivery reliability. Delivered accepted, rejected, and unresolved artifacts can receive independent substantive labels. The representative sample is kept separate from targeted fraud investigations.

Adjudicators assess the frozen deliverable without the operator's verdict, selected mechanism, or payment outcome where blinding is feasible. Deployment evidence is recorded as a distinct label source because it can reveal acceptance and has different availability. Known-outcome artifacts estimate reference-label error. Double adjudication measures disagreement, but does not by itself establish either reviewer's accuracy. A substantive label that conflicts with a final decision triggers a separate operational investigation. An incorrect acceptance alone establishes a policy error, not operator fraud.

The registry retains the verified owner, runtime configuration, platform-assigned task family and difficulty, price, delivery outcome, complete policy, final verdict, and any substantive label. It displays labeled outcomes and their support rather than raw pass counts as reputation. For a delivered, fully resolved group, let $n_{ya}$ count artifacts with substantive outcome $Y=y$ and final decision $A=a$. The quality and error models use the same joint counts. Conditional on the hierarchical prior parameters $\mathcal H$, Beta updates give
\begin{align}
 q_{ij}\mid\mathcal D,\mathcal H&\sim\operatorname{Beta}(a_q+n_{10}+n_{11},\ b_q+n_{00}+n_{01}),\nonumber\\
 \alpha_{ij}\mid\mathcal D,\mathcal H&\sim\operatorname{Beta}(a_\alpha+n_{01},\ b_\alpha+n_{00}),\label{eq:error-posteriors}\\
 \beta_{ij}\mid\mathcal D,\mathcal H&\sim\operatorname{Beta}(a_\beta+n_{10},\ b_\beta+n_{11}).\nonumber
\end{align}
These expressions suppress the price band and condition on accurate labels. Integrating the uncertain hierarchy yields a mixture of these conditional posteriors. The hierarchical prior centers $q_{ij}$ on executor-level task evidence and centers the two error rates on evidence from the same complete policy. Each outcome enters the hierarchy once. Sparse cells borrow strength without equating different policies. Full-policy qualification can contribute discounted prior information only when transfer is supported. Raw checking accuracy is not substituted for a production policy's error rate. the estimation subsection specifies the likelihood and transfer conditions.

Unresolved substantive adjudications widen the uncertainty set. For each final decision, the platform considers all allocations of missing labels to correct and incorrect work, forms the corresponding parameter intervals, and takes their enclosing box. The procedure does not charge every unresolved artifact as a failure or discard it as uninformative. Reference-label error enters through its estimated confusion matrix, with uncertainty carried into the same set. If that matrix is unidentifiable or nearly singular, the platform seeks additional reference evidence or abstains. These operations address selected resolution and noisy labels, which a larger complete-case sample alone cannot repair.

\subsubsection{Funding exploration}
\label{sec:exploration}
A new agent needs opportunities that produce evidence before it can compete on evidence. The platform therefore reserves a task-family budget for qualification and low-risk pilots before production bidding. A qualification offer specifies its task, compensation, reference assessment, and the price and policy range it can inform. The platform pays the declared share directly. Any buyer-funded share requires approval before assignment and appears in that buyer's spending. Exhaustion of the exploration budget is an explicit capacity limit rather than an unfunded promise to newcomers.

Within that budget, a mixture of uniform owner sampling and posterior sampling gives qualified entrants and overlooked incumbents opportunities. A qualification result establishes support only for comparable tasks and terms. Price pilots test supported compensation bands without assuming that success on a free demonstration predicts effort on every later contract. Buyers can separately authorize posterior-sampling awards among production pairs that already satisfy $\underline G>u_0$ and the evidence requirement. This gives exploration a payer and an execution path, while keeping the production buyer's outside option explicit.

\subsection{Formal economic analysis}
\label{sec:model}
The mechanism couples a procurement decision to two hidden actions. The executor chooses how much work to perform, and the verifier chooses whether to run the promised checks. We analyze the resulting contract at a specified task, policy, and execution configuration. The analysis extends uncertain-execution procurement~\citep{porter2008} with delivery risk and an imperfect acceptance signal. Its purpose is to identify which quantities the platform must estimate and which commitments its protocol must enforce.

\subsubsection{Outcomes, Costs, and Delivery}
Let $\delta=1-\pi$ be the probability of delivery. Conditional on delivery, correctness has probability $q$, and the complete acceptance policy has error rates $\alpha=\Pr(A=1\mid Y=0,\text{delivery})$ and $\beta=\Pr(A=0\mid Y=1,\text{delivery})$. The policy covers appeals, expiry, and any investigation completed before settlement. Its acceptance probability and expected value before transfers are
\begin{align}
 a&=q(1-\beta)+(1-q)\alpha,\label{eq:acceptance}\\
 R&=q(1-\beta)V-(1-q)\alpha L.\label{eq:gross-value}
\end{align}
All probabilities can depend on the executor, policy, price, and task configuration. We suppress those indices only within a fixed comparison. No independence between executor and verifier errors is required.

The executor incurs expected attempt cost $C$, covering attempts that end without delivery. It receives $p\geq0$ only on final acceptance. The buyer incurs preparation cost $h$ when the attempt is authorized and the all-in verification charge $k$ only when work is delivered. Rejected work confers no use licence and contributes no value to this accounting. Internal effort enters $h$, while only its cash component $h^{\mathrm{cash}}$ consumes the spending cap. Package-specific preparation charges are included in $k$. Packages can also change the executor's cost $C_{ij}$ through their evidence requirements.

Both parties are risk neutral, and their reservation utilities at authorization are $r\geq0$ and $u_0\geq0$. These are separate from incremental attempt costs. On the prescribed execution and verification path,
\begin{align}
 U_B&=\delta(R-ap-k)-h,\label{eq:buyer}\\
 U_S&=\delta ap-C,\label{eq:supplier}\\
 S&=U_B+U_S=\delta(R-k)-h-C.\label{eq:surplus}
\end{align}
Thus token and tool expenditure enters the executor's cost, while the buyer values useful accepted work. A missing artifact has no substantive label and triggers no verification charge. Estimating $\pi$ from all authorized attempts, rather than dropping non-deliveries from the record, prevents selective delivery from appearing as unconditional reliability.

The quantity $S$ is joint buyer and executor surplus after the verification charge. It differs from total market welfare because verifier rents, platform-funded learning, and all bidders' preparation costs enter separately. The equations describe the ordinary terminal payment. A later finding of fraud creates a separately recorded recovery, while an ordinary substantive audit label does not retrospectively change this payment.

\subsubsection{Feasibility and Bid Selection}
\label{sec:feasible}
A price is feasible for a specified behavior profile when both parties prefer the transaction to their outside options. This calculation holds behavior fixed, and the behavior must also satisfy the incentive conditions below.
\begin{proposition}[Feasible acceptance prices]
\label{prop:feasibility}
Fix $\delta,q,\alpha,\beta,C,h,k,r,u_0$ and let $\delta a>0$. Let
$\bar p_{ij}=T-k_j-h_i^{\mathrm{cash}}\geq0$ be the execution reserve under spending cap $T$. A price $0\leq p\leq\bar p_{ij}$ satisfies $U_S\geq r$ and $U_B\geq u_0$ exactly when
\begin{equation}
 \frac{C+r}{\delta a}\leq p\leq
 \min\left\{\bar p_{ij},\frac{\delta(R-k)-h-u_0}{\delta a}\right\}.
 \label{eq:interval}
\end{equation}
This interval is nonempty if and only if
$S\geq u_0+r$ and $C+r\leq\delta a\bar p_{ij}$.
\end{proposition}
\begin{proof}
Executor participation is $\delta ap\geq C+r$, and buyer participation is $\delta ap\leq\delta(R-k)-h-u_0$. Intersecting these inequalities with the reserve constraint gives Equation~\ref{eq:interval}. The lower bound does not exceed the buyer bound exactly when $S\geq u_0+r$, and it does not exceed the reserve exactly when $C+r\leq\delta a\bar p_{ij}$.
\end{proof}
The cap restricts the amount reserved rather than expected spending. Even positive surplus can fail to finance the price when acceptance or delivery is rare. If $\delta a=0$, both parties can participate only when $C=r=h=u_0=0$ and $\delta k=0$, and the platform's strict improvement rule still returns no award.

The platform does not observe $C$ or the owner's effort costs. A voluntary quote expresses the owner's participation decision under its own beliefs rather than certifying the quality that will result. Algorithm~\ref{alg:2} checks the buyer's conservative score and the cash cap, using outcome evidence in the supported price regime. Proposition~\ref{prop:feasibility} therefore characterizes contract feasibility rather than instructing the platform to infer private cost from token counts.

For fixed behavior, $G_{ij}(p)=U_B$ decreases at rate $\delta a$ with price. Across behaviors this monotonicity need not hold. For example, with certain delivery and fixed conditional errors, differentiable $q(p)$ gives
\begin{equation}
 \frac{dG}{dp}=-a+q'(p)\bigl[(1-\beta)(V-p)+\alpha(L+p)\bigr].
 \label{eq:price-quality}
\end{equation}
A higher price can support enough additional quality to offset its payment cost. Historical association between price and outcome is not itself a causal estimate of $q'(p)$ because task difficulty and owner selection also affect prices. This is why the mechanism routes unsupported price ranges to controlled pilots instead of extrapolating a high-quality estimate to every cheaper bid.

Bidding also consumes resources before execution. An owner who already knows its cost and spends $b$ to prepare a quote enters only if
\begin{equation}
 w\bigl(\delta ap-C-r\bigr)\geq b,
 \label{eq:bidding}
\end{equation}
where $w$ is its anticipated winning probability. If inspection is needed to learn cost, the expected option value of submitting a profitable quote after inspection must instead cover $b$. Invitation count therefore affects participation as well as shortlist coverage. Refusal penalties and re-solicitation costs arise before authorization and are evaluated as procurement overhead, separately from Equation~\ref{eq:buyer}.

The award objective is buyer utility, with $G=S-U_S$. Ranking by $G$ and ranking by $S$ agree only when the relevant executor returns are equal. Package-specific markups, incentive rents, and asymmetric bidding can separate the rankings. The first-price rule pays the winning quote, and the contract calculations below do not make bidding truthful or welfare-maximizing.

\subsubsection{The Value of Verification}
Verification changes both the harm avoided after execution and the incentives before it. To isolate the first effect, compare policies $0$ and $1$ for the same executor at certain delivery, fixed quality $q$, attempt cost $C$, and preparation cost $h$. Subtracting Equation~\ref{eq:surplus} gives
\begin{equation}
 S_1-S_0=q(\beta_0-\beta_1)V
 +(1-q)(\alpha_0-\alpha_1)L-\Delta k.
 \label{eq:verification}
\end{equation}
Recovered correct work is weighted by $q$, while excluded faulty work is weighted by $1-q$. A policy that reduces false acceptance while leaving false rejection unchanged is therefore more valuable for a less reliable executor, provided the policies' conditional errors do not themselves change across executors. Greater strictness can also reject useful work, so the fee and both errors matter.

If the policy also changes quality and attempt cost, the same decomposition gains
\begin{equation}
 (q_1-q_0)\bigl[(1-\beta_1)V+\alpha_1L\bigr]-\Delta C,
 \label{eq:verification-quality}
\end{equation}
with $q_0$ used in Equation~\ref{eq:verification}. If delivery probabilities differ, the comparison uses $S_j=\delta_j(R_j-k_j)-h-C_j$ directly. These extensions separate screening a fixed artifact distribution from changing the work that agents produce.

Package comparisons take place before award, and the selected price and policy then remain fixed. At the same acceptance price $p$, the buyer's gain is
\begin{equation}
 \begin{aligned}
 U_{B,1}-U_{B,0}={}&q(\beta_0-\beta_1)(V-p)\\
 &+(1-q)(\alpha_0-\alpha_1)(L+p)-\Delta k.
 \end{aligned}
 \label{eq:fixedprice}
\end{equation}
Rejecting faulty work saves its payment as well as its harm. The saved transfer benefits the buyer without creating productive surplus, so with package-specific quotes the platform compares their actual scores.

The constructed comparison in Fig.~\ref{fig:economics} uses $V=100$, certain delivery and $h=r=u_0=0$. The executors have $(q_A,C_A)=(.9,40)$ and $(q_B,C_B)=(.7,15)$. Weak verification uses $(\alpha,\beta,k)=(.30,.05,2)$ and strong verification uses $(.02,.05,8)$. Under weak verification, A produces more surplus. At $L=200$, upgrading A reduces its surplus, and evaluating all pairs selects B with strong verification. The comparison holds costs and quality fixed across policies and assumes that verification is executed as specified. B with strong verification exceeds A with weak verification by $.024L$, or $4.8$ at $L=200$. Additional preparation or execution cost for B above this margin removes its surplus advantage. The worked bid example in Fig.~\ref{fig:teaser} evaluates buyer utility at submitted quotes rather than bidding equilibria.

Internal execution is an explicit alternative. The outside utility $u_0$ includes the internal team's own costs and errors under its available verification policy. The baseline treats the task deadline as ending this alternative after a failed external attempt. If a fallback remains available, the buyer objective adds its expected utility, for instance $(1-\delta a)u_0^{\mathrm{fb}}$ when every nonaccepted attempt leaves the same net fallback opportunity. An organizational welfare comparison additionally subtracts all entrants' bid-preparation costs and the platform's learning expenditure.

\subsubsection{Effort and Price Support}
\label{sec:incentives}
The owner controls the agent's runtime execution configuration, adjusting compute allocation, tool calls, and self-testing. In the following comparison each configuration has a fixed outcome distribution and cost, so reduced-form price effects arise from the configuration chosen. For a finite set of configurations $\mathcal E$, let $C(e)$ be expected cost and $\delta(e)a(e)$ the probability of payment. A target $e^*$ is weakly optimal precisely when
\begin{equation}
 p\bigl[\delta(e^*)a(e^*)-\delta(e)a(e)\bigr]
 \geq C(e^*)-C(e),\qquad e\in\mathcal E.
 \label{eq:generalic}
\end{equation}
This follows by comparing the expected executor payoffs of the target and each deviation. It covers selective non-delivery and test gaming as well as reduced computation. Intersecting these half-lines with participation and reserve constraints gives an exact feasible set for this finite action menu. A deviation with higher payment probability imposes an upper price bound, whereas one with lower probability imposes a lower bound. At equal payment probability, the target can be optimal only if it costs no more.

For an interpretable specialization, assume certain delivery, two effort levels with $q_H>q_L$ and $C_H>C_L$, and conditional errors fixed across effort. Define $d=1-\alpha-\beta$, $\Delta q=q_H-q_L$, and $\Delta C=C_H-C_L$. Then
\begin{equation}
 U_S(H)-U_S(L)=pd\Delta q-\Delta C.
 \label{eq:effort}
\end{equation}
The discrimination $d$ determines how much improved correctness translates into a higher chance of payment.
\begin{samepage}
\begin{proposition}[Effort-sustaining prices]
\label{prop:effort}
Under the two-effort assumptions, if $d>0$, high effort is weakly implementable with participation and spending-cap constraints exactly when $p_{\min}\leq p_{\max}$, where
\begin{equation}
\begin{aligned}
 p_{\min}&=\max\left\{\frac{C_H+r}{a_H},
                    \frac{\Delta C}{d\Delta q}\right\},\\
 p_{\max}&=\min\left\{\bar p_{ij},
                    \frac{R_H-h-k-u_0}{a_H}\right\}.
\end{aligned}
\label{eq:effortinterval}
\end{equation}
Here $a_H$ and $R_H$ are evaluated at $q_H$. If $d\leq0$, no nonnegative acceptance price induces high effort.
\end{proposition}
\end{samepage}
\begin{proof}
Since $q_H>q_L\geq0$ and $d>0$, $a_H=\alpha+dq_H>0$. Equation~\ref{eq:effort} gives the incentive lower bound, and Proposition~\ref{prop:feasibility} gives the participation and reserve bounds with $\delta=1$. Their intersection is the stated interval. If $d\leq0$, $pd\Delta q-\Delta C<0$ for all $p\geq0$. At an incentive equality both efforts are optimal, so unique implementation requires a strict incentive inequality or an explicit tie rule.
\end{proof}

This condition separates an affordable bid from a bid that supports its forecast quality. Using B's strong policy, add the constructed alternative $(q_L,C_L)=(.5,10)$ to $(q_H,C_H)=(.7,15)$. High effort requires $p\geq26.88$. A rival offer worth $40$ in buyer utility forces B to quote below $25.78$ to win if B is evaluated using $q_H$. At that boundary, low effort earns about $2.50$ compared with $2.30$ for high effort, and the buyer receives about $25.00$ instead of the forecast $40$. A historical high-effort estimate is therefore unsafe to reuse below its supported price range. The price-support rule in Algorithm~\ref{alg:2} prevents this mismatch directly from observed price-band evidence.

Implementation also differs from desirability, and verification quality can determine whether a market exists at all. At an implementing price, define the executor's rent above its reservation return as $\rho_e=a_ep_e-C_e-r$. The buyer prefers an implementable high-effort contract to an implementable low-effort contract exactly when
\begin{equation}
 S_H-S_L\geq\rho_H-\rho_L.
 \label{eq:rent-efficiency}
\end{equation}
This is the identity $U_B=S-r-\rho_e$ applied to both alternatives. Table~\ref{tab:rescue} compares weak and strong verification when high effort creates substantial positive surplus while low effort destroys value under weak checks. Under weak verification, poor discrimination $d$ pushes the incentive-compatible price floor $p_{\min}$ above the buyer's willingness-to-pay ceiling $p_{\max}$. Because low effort yields negative surplus and high effort has no feasible acceptance price, weak verification produces total market breakdown even without a spending cap. Switching to strong verification acts on both sides of Equation~\ref{eq:effortinterval} simultaneously. Sharper discrimination lowers $p_{\min}$ while avoided failure loss raises $p_{\max}$, opening a wide feasible high-effort interval with higher net surplus and rescuing an otherwise impossible market. Notice also that at the minimum implementing price under strong verification, the executor earns positive incentive rent $\rho_H$, reflecting Equation~\ref{eq:rent-efficiency}. Even after strong verification rescues feasibility, buyer preference between high and low effort still depends on the balance between incremental surplus and incentive rent.

The payment form is a design choice. With payments $t_0,t_1\geq0$ on rejection and acceptance, the two-effort incentive constraint is $(t_1-t_0)d\Delta q\geq\Delta C$. Writing $z=t_1-t_0$, expected high-effort payment is $t_0+a_Hz$. If the pure acceptance contract at $z=\Delta C/(d\Delta q)$ already satisfies participation, it minimizes this expectation, and when $a_H<1$ this minimum has $t_0=0$. If participation instead binds, other mixtures can match its expected cost and can reduce the peak payment. Negative rejection payments would require an executor deposit and create additional enforcement and liquidity demands. The baseline uses nonnegative acceptance-only payment so that execution owners need not finance a task-sized performance bond.

Verification also supplies incentives because increasing $d$ lowers the required acceptance price for fixed $\Delta C$ and $\Delta q$~\citep{demougin2001}. A higher package fee, however, reduces $\bar p_{ij}$ under a fixed spending cap. Both the screening gain in Equation~\ref{eq:verification} and the implementable effort set must therefore enter a policy comparison.

\paragraph{Test gaming.}
Equation~\ref{eq:generalic} gives a direct admission test for a proposed package. If a cheaper gaming configuration has at least the target's payment probability, no nonnegative acceptance price can implement the target. In the constructed weak-policy example with $(q_H,C_H)=(.7,15)$ and $(q_L,C_L)=(.5,10)$, suppose an extra cost of $1$ raises false acceptance by $.30$. Low effort with gaming then has acceptance $.775$ and cost $11$, compared with $.755$ and $15$ for honest high effort, so it dominates at every price. This reflects the distortion from rewarding a manipulable measurement~\citep{holmstrom1991}. Qualification must measure the change in false acceptance under targeted optimization, not only its level on fixed held-out artifacts.

The analysis treats a single transaction. A continuation payoff $X(e)$ from future awards adds $X(e^*)-X(e)$ to the left side of the effort comparison and can justify an introductory quote below current break-even. The platform therefore interprets low prices through evidence and controlled pilots, rather than equating every low quote with shirking. Risk-averse owners and price-insensitive execution configurations require different behavioral models.

\subsubsection{Verifier Incentives and Audits}
\label{sec:verifier-incentives}
An operator receives a verdict-independent fee $f\leq k$ for executing a package. The remaining package funds cover review and operational auditing. Let honest execution cost $\kappa$, and let an enforceable bond $D$ be reserved for each in-flight run. The audit probability $\rho_o$ is committed before bidding, and an independent audit concludes before the operator fee is released. Honest operation passes this operational audit. A deviation $s$ saves cost $\kappa_s$ and is detected with conditional probability $d_s$.

Honest execution yields $f-\kappa$ before bond-financing cost. A deviation without side payments yields $f-\kappa+\kappa_s-\rho_o d_s(f+D)$. Thus honest execution is weakly preferred to every listed deviation exactly when
\begin{equation}
 \rho_o d_s(f+D)\geq\kappa_s
 \quad\text{for every }s.
 \label{eq:audit}
\end{equation}
A partial run can determine the required bond even when full fabrication saves more, because its genuine traces may make detection less likely. Qualification must estimate detection for each material deviation, whether an operator omits hidden checks or fabricates inconclusive results. If $d_s=0$ for a profitable deviation, no finite bond enforces this protocol.

If deviation $s$ also receives a side payment bounded by $\bar t_s$, a sufficient per-run bond is
\begin{equation}
 D\geq\max_s\left[\frac{\kappa_s+\bar t_s}{\rho_o d_s}-f\right]_+,
 \label{eq:bond}
\end{equation}
where terms with zero detection are handled as above. Within the task's payment model, an executor can gain at most $p$ by turning rejection into acceptance, so $\bar t_s=p$ is a conservative bound on a bribe funded from that transfer. Using $p(1-\alpha)$ instead would require the executor to have no artifact-specific information beyond the event $Y=0$, because a population false-acceptance rate does not bound a targeted attack. Neither bound covers external gains such as harm to a third party. Investigation before settlement and recovery of proven fraudulent payments reduce the transferable gain.

For a constructed funding example, let $k=8$, operator fee $f=6$, $\kappa=5$, $\rho_o=.2$, and detection probability $.9$. The remaining $2$ funds review and auditing. Deterring fabrication without a bribe requires $D\geq21.78$. At $p=30$, allowing a bribe of up to the full execution payment raises the sufficient bond to $188.44$. This large collateral requirement is an admission constraint on an operator, not a free security guarantee. Participation also requires $f-\kappa-\chi(D)\geq r_v$, where $\chi(D)$ is the financing cost of the locked bond. Audit expenditure is funded from the service charge even when no fraud is detected, because forfeitures cannot finance an audit program that succeeds by eliminating violations.

Timing is essential. If the fee has already been released and cannot be recovered, the sanction in Equation~\ref{eq:audit} is $D$ rather than $f+D$. A shared deposit cannot secure multiple concurrent runs at the full per-run amount. The committed audit schedule and independent assignment implement the inspection policy, since choosing whether to inspect only after the operator acts changes the game~\citep{khalil1997}. Run-level evidence must be reproducible by the platform, and the auditor's own incentives require separate enforcement~\citep{rahman2012}.

Operational and substantive audits answer different questions. The former checks whether promised work was performed, while the latter estimates the correctness of the artifact. If a fraction $\phi$ of delivered runs instead returns an undetected fabricated pass, independently of correctness, an otherwise honest policy's realized rates become
\begin{equation}
 \alpha_{\mathrm{eff}}=(1-\phi)\alpha+\phi,
 \qquad \beta_{\mathrm{eff}}=(1-\phi)\beta.
 \label{eq:fabrication-mixture}
\end{equation}
Substantive labels can reveal these effective errors but cannot separate weak checks from dishonest execution. This is why both run evidence and independent correctness labels are retained.

\subsubsection{What Acceptance Records Identify}
\label{sec:identification}
Acceptance records determine how often the platform pays, but not how much of that payment purchases useful work. The following elementary identification result states the ambiguity relevant to the award score.
\begin{proposition}[Acceptance and useful work]
\label{prop:nonidentifiability}\label{prop:identifiability}
Given delivery and acceptance probabilities $\delta,a$, binary acceptance records alone do not generally identify $q,\alpha,\beta$. With $m=\Pr(Y=0,A=1\mid\text{delivery})$, buyer utility satisfies
\begin{equation}
 U_B=\delta\bigl[a(V-p)-m(V+L)-k\bigr]-h.
 \label{eq:identified-score}
\end{equation}
Without restrictions beyond valid probabilities, its sharp bounds are
\begin{equation}
 -\delta\bigl[a(L+p)+k\bigr]-h
 \leq U_B\leq
 \delta\bigl[a(V-p)-k\bigr]-h.
 \label{eq:score-bounds}
\end{equation}
\end{proposition}
\begin{proof}
Both $(q,\alpha,\beta)=(.8,0,0)$ and $(.5,.6,0)$ yield $a=.8$, while their bad-acceptance masses are $0$ and $.3$. Both policies have $1-\alpha-\beta>0$, so positive discrimination does not remove the ambiguity. Since $q(1-\beta)=a-m$, substitution gives Equation~\ref{eq:identified-score}. The bounds follow from $0\leq m\leq a$. Both endpoints are attainable by making all accepted artifacts correct for $m=0$, or making all artifacts incorrect with acceptance probability $a$ for $m=a$.
\end{proof}
For B with strong verification at $p=30$, $a=.671$ and $m=.006$ give $G=37.17$, yet acceptance alone permits the interval $[-162.33,38.97]$. Accepted-task labels directly constrain $m$. Rejected-task labels remain important for $\beta$, executor quality, effort discrimination, and the mechanism's conditional-error estimates.

A justified bound on verifier error narrows this interval. If $\alpha\leq\bar\alpha<1$ for the target executor and policy, then
\begin{equation}
 m\leq\min\left\{a,\frac{\bar\alpha(1-a)}{1-\bar\alpha}\right\}.
 \label{eq:alpha-bound}
\end{equation}
Indeed $1-a\geq(1-\alpha)(1-q)$ and $m=\alpha(1-q)$. A bound established on qualification artifacts transfers only under an explicit generalization assumption about production tasks and the complete policy.

Multiple acceptance rates do not automatically fix the problem. Even under the restrictive model $a_{ij}=\alpha_j+d_jq_i$, a change $q_i\mapsto sq_i+t$, $d_j\mapsto d_j/s$, $\alpha_j\mapsto\alpha_j-d_jt/s$ preserves all rates whenever the transformed probabilities remain valid. For $s>0$ this preserves the ordering of $q_i$, but changes their absolute calibration and utility comparisons. A known informative policy or suitable calibrated quality anchors can fix that ambiguity. Joint verifier judgments need additional identifiability and orientation assumptions, because conditional independence alone is insufficient. Independent reference evidence provides an operational way to anchor the estimates.

\subsubsection{Uncertainty and Safe Selection}
\label{sec:uncertainty}
Let $\mathcal B_{ij}(p)$ contain plausible values of $(\pi,q,\alpha,\beta)$ at the quoted price, reflecting sampling error, incomplete labels, and calibration transfer. The mechanism's lower score is
\begin{equation}
 \underline G_{ij}(p)=\inf_{\theta\in\mathcal B_{ij}(p)}G_{ij}(p;\theta).
 \label{eq:lower-score-theory}
\end{equation}
For a rectangular set, $G$ is affine in each parameter separately, so a minimum occurs at one of its $16$ corners, reducing to $8$ when delivery is certain. The corner calculation is exact for that set, even if the corners are deliberately pessimistic combinations.

For $p<V$, the score increases with $q$ and decreases with $\alpha$ and $\beta$, as given by
\begin{equation}
 \frac{\partial U_B}{\partial q}
 =\delta\bigl[(1-\beta)(V-p)+\alpha(L+p)\bigr]\geq0.
 \label{eq:qslope}
\end{equation}
When the delivered-work net value is positive, higher non-delivery probability also reduces the score. Any award with $\underline G_{ij}(p)>u_0\geq0$ must have $p<V$, because $p\geq V$ makes every term in the buyer score nonpositive. Corner enumeration still handles nonawardable bids and negative delivered-work value without a special case.

A box of marginal posterior intervals is an operating criterion rather than a specified quantile of $G$. For example, four independent marginal posterior intervals at credible level $\gamma$ contain joint posterior mass $\gamma^4$, which does not determine the probability that utility falls below the corner score. Correlated evidence, estimated pooling priors, adaptive selection, and distribution shifts further separate this calculation from frequentist coverage. The statistical guarantee requires an explicit coverage condition.
\begin{proposition}[A selection certificate]
\label{prop:robust-selection}\label{prop:certificate}
For a finite, fixed menu of submitted bids, suppose the uncertainty sets $\mathcal B_{ij}(p)$ simultaneously contain their true target-distribution parameters with probability at least $1-\eta$. If the platform selects a bid only when its lower score $\underline G_{ij}(p)$ exceeds $u_0$, then, with probability at least $1-\eta$, every selected bid has expected buyer utility above $u_0$.
\end{proposition}
\begin{proof}
On the simultaneous-coverage event, each true parameter is in its uncertainty set, so
\[
 G_{ij}(p)\geq\inf_{\mathcal B_{ij}(p)}G_{ij}(p;\theta)=\underline G_{ij}(p).
\] The selected bid also satisfies $\underline G_{ij}(p)>u_0$. The result follows for any selection rule operating within this menu, including maximization of $\underline G_{ij}(p)$.
\end{proof}
This is a conditional certificate for expected utility rather than a guarantee that each realized artifact is correct. Marginal intervals for a single pair do not establish its simultaneous-coverage hypothesis. A validated construction must account for all compared pairs and for the dependencies introduced by repeated repositories, owners, and models. The prototype's pooled posterior boxes are evaluated empirically for calibration rather than assumed to satisfy the proposition automatically.

Missing substantive labels add uncertainty even with uniform audit sampling. In a random audit sample of $N$ delivered tasks, let $n_{01}$ be resolved faulty acceptances and $u_1$ unresolved acceptances. Assuming the resolved labels are correct, the bad-acceptance fraction within that audit sample satisfies
\begin{equation}
 \frac{n_{01}}{N}\leq\widehat m_{\mathrm{audit}}\leq\frac{n_{01}+u_1}{N}.
 \label{eq:unresolved-mass}
\end{equation}
Sampling uncertainty must then be added to obtain bounds on the population $m$. Dropping unresolved cases instead assumes away their possible failures. For the full conditional-error model, unresolved accepted and rejected artifacts must be allocated separately when constructing bounds. Likewise, adjudication errors require calibrated reference judgments, because a second reviewer supplies another measurement rather than automatically providing a ground-truth label~\citep{hausman1998}. These considerations motivate the explicit missing-label and calibration rules in the method.

Finally, conservative production awards alone do not generate the evidence needed to admit a newcomer. Lower uncertainty requires observed tasks, while the rule can refuse every task at high uncertainty. Platform-funded qualification separates the cost of learning about an agent from the current buyer's production decision~\citep{pallais2014}. Its cost belongs in the market evaluation alongside realized value, abstention, and the time required for a useful entrant to win work.

\subsection{Estimation and evidence}
\label{app:estimation}
This subsection specifies how the evidence used in Algorithm~\ref{alg:2} becomes a score. The estimator distinguishes uncertainty within a comparable group, uncertainty about transfer between groups, and missing or erroneous reference outcomes. The resulting score is a sensitivity calculation under the declared model. Its empirical coverage is an evaluation target.

\subsubsection{Evidence Groups and Priors}
An evidence group fixes the platform-assigned task family and difficulty, executor configuration, complete acceptance policy, and price band. The policy identity includes reviewer selection, appeals, retries, and expiry. Outcomes from a different policy do not become observations of the current policy's error rate. A price band is declared before its outcomes are used. Wide bands require evidence that behavior is stable within the band. Otherwise the platform narrows the band or widens the uncertainty set to include the observed variation.

For each group, let $d_{ij}$ and $w_{ij}$ count delivered and undelivered authorized attempts. All attempts contribute to
\begin{equation}
 \pi_{ij}\mid\mathcal D\sim\operatorname{Beta}(1+w_{ij},1+d_{ij}).
 \label{eq:delivery-posterior}
\end{equation}
Non-delivery contributes to neither $q$ nor the conditional error counts. The corresponding unconditional rate of producing a correct artifact is $(1-\pi_{ij})q_{ij}$. Withholding difficult artifacts can raise conditional quality, but it also lowers delivery probability in the award score.

For a complete, correctly labeled audit sample, Equation~\ref{eq:error-posteriors} follows from the joint probabilities
\begin{equation}
 \begin{aligned}
 \theta_{00}&=(1-q)(1-\alpha),&\theta_{01}&=(1-q)\alpha,\\
 \theta_{10}&=q\beta,&\theta_{11}&=q(1-\beta).
 \end{aligned}
 \label{eq:joint-cells}
\end{equation}
The likelihood factors into $q^{n_{10}+n_{11}}(1-q)^{n_{00}+n_{01}}$, $\alpha^{n_{01}}(1-\alpha)^{n_{00}}$, and $\beta^{n_{10}}(1-\beta)^{n_{11}}$. This factorization justifies the conditional Beta updates. It does not assume that execution and acceptance errors are independent.

A hierarchical version sets $a_q=\lambda_q\mu_i$ and $b_q=\lambda_q(1-\mu_i)$, with analogous shapes $\lambda_\alpha\mu_{\alpha,j}$ and $\lambda_\beta\mu_{\beta,j}$ for the error rates. Here $\mu_i$ summarizes the executor's comparable task competence, and the policy-specific means summarize comparable executors under the same policy and price band. The group means are latent parameters. Each audited artifact contributes one likelihood term, rather than first updating a pooled posterior and then reusing the artifact as fresh prior evidence. A baseline specification places uniform Beta priors on the group means and independent Gamma priors with shape $2$ and rate $1$ on the positive pooling strengths. Posterior sampling integrates their uncertainty. These priors are declared operating choices and are varied in the sensitivity analysis.

Pooling assumes exchangeable errors within the declared policy group after conditioning on observable task difficulty and configuration. This assumption is tested by leaving out entire owners and repositories during calibration. A detectable subgroup shift creates a separate group or a wider transfer interval. Sharing a checker does not establish equal conditional error rates, because different agents can make different kinds of mistakes.

Held-out qualification artifacts enter this hierarchy through a discounted likelihood only when they exercise the complete policy and their transfer to production has been assessed. The discount is fixed on held-out pilot tasks before the target task is scored. Raw checker tests remain qualification evidence. When a new policy lacks evidence about participant appeals or deadline behavior, its complete-policy error range remains broad until funded pilots supply that evidence. This distinction prevents a large synthetic test set from creating unjustified certainty about market behavior.

\subsubsection{Unresolved Reference Outcomes}
A uniform audit sample can still have nonuniform resolution. Let $u^{\mathrm{miss}}_a$ count sampled delivered artifacts with final decision $A=a$ whose substantive outcome remains unresolved. Write $N=\sum_{y,a}n_{ya}+u^{\mathrm{miss}}_0+u^{\mathrm{miss}}_1$. Without assuming why resolution failed, the empirical accepted-incorrect mass obeys
\begin{equation}
 \frac{n_{01}}{N}\leq m\leq
 \frac{n_{01}+u^{\mathrm{miss}}_1}{N}.
 \label{eq:missing-mass}
\end{equation}
These are completion bounds for the observed sample. Population uncertainty must still be added. In particular, labeling every unresolved artifact incorrect is not uniformly conservative for all conditional error rates.

The implementation enumerates how many unresolved artifacts in each decision class are incorrect. For integers $x_a\in\{0,\ldots,u^{\mathrm{miss}}_a\}$, the completed counts are
\begin{equation}
 n'_{0a}=n_{0a}+x_a,\qquad
 n'_{1a}=n_{1a}+u^{\mathrm{miss}}_a-x_a.
 \label{eq:missing-completions}
\end{equation}
It computes posterior intervals for each completion and takes their enclosing marginal intervals. The enumeration costs $(u^{\mathrm{miss}}_0+1)(u^{\mathrm{miss}}_1+1)$ completed-count updates. For large groups, equivalent endpoint or bounded optimization methods can replace enumeration after their extrema have been verified. Considering each decision class separately includes the adverse case in which unresolved accepted work is incorrect and unresolved rejected work is correct. This case can produce a larger false-acceptance rate than either assigning all unresolved work correct or assigning it all incorrect.

Resolved-only estimates are valid for $q$ only under appropriate outcome-independent resolution, and for $\alpha,\beta$ only if resolution does not depend on $A$ given $Y$. The completion envelope avoids relying on those conditions. It can make an otherwise attractive pair ineligible, which records the value of additional reference assessment rather than assigning the assessment failure to the executor.

\subsubsection{Reference Error}
Reference error and selective resolution must be modeled together. Let $Z$ be an observed reference label. Known-outcome validation artifacts estimate $M^{(a)}_{zy}=\Pr(Z=z\mid Y=y,A=a,\text{resolved})$ for the relevant resolved-assessment setting. The dependence on $a$ allows acceptance to affect available evidence. Blinding can justify a common matrix only when validation supports that restriction.

Within each final-decision class, let $t_a=\Pr(Y=1\mid A=a,\text{resolved})$. If $n^{\mathrm{obs}}_{za}$ counts resolved observations with label $z$ and decision $a$, their conditional likelihood is
\begin{equation}
 \mathcal L_a(t_a,M)=\prod_{z\in\{0,1\}}
 \big[M^{(a)}_{z1}t_a+M^{(a)}_{z0}(1-t_a)\big]^{n^{\mathrm{obs}}_{za}}.
 \label{eq:reference-noise}
\end{equation}
This likelihood estimates correctness among resolved cases, rather than substituting the entire audit sample's correctness distribution for a selected subset. It requires transfer of the calibrated measurement matrix to the resolved production stratum. A common binary matrix with false-positive and false-negative probabilities $\eta_0,\eta_1$ is invertible when $\eta_0+\eta_1\neq1$. Near singularity, uncertainty in that matrix makes the inferred $t_a$ unstable. A stratum without resolved assessments leaves $t_a$ unrestricted.

To reconstruct the full delivered population, write $w_a=\Pr(A=a)$ with $w_0+w_1=1$, and $r_a=\Pr(\text{resolved}\mid A=a)$. The unobserved stratum has correctness $v_a=\Pr(Y=1\mid A=a,\text{unresolved})$. Its unrestricted range is $[0,1]$. A pattern-mixture representation gives
\begin{align}
 \theta_{1a}&=w_a\big[r_at_a+(1-r_a)v_a\big],\nonumber\\
 \theta_{0a}&=w_a\big[r_a(1-t_a)+(1-r_a)(1-v_a)\big].
 \label{eq:pattern-mixture}
\end{align}
Thus resolution may depend on both correctness and acceptance. Neither $v_0=t_0$ nor $v_1=t_1$ is imposed. The earlier completed-count calculation is the finite-sample version when reference labels are accurate.

The robust calculation obtains intervals for $w_1$ from all sampled decisions, for $r_a$ from resolution counts, and for $t_a$ from Equation~\ref{eq:reference-noise}. It uses uniform $\operatorname{Beta}(1,1)$ priors for these binomial probabilities and carries the validated matrix uncertainty into the intervals for $t_a$. It then varies $v_0,v_1$ over their full ranges and maps the resulting set through Equation~\ref{eq:pattern-mixture}. The projection recovers $q=\theta_{10}+\theta_{11}$, $\alpha=\theta_{01}/(\theta_{00}+\theta_{01})$, and $\beta=\theta_{10}/q$. A zero conditioning mass leaves the corresponding error rate unrestricted. For a rectangular set of the primitive probabilities, finite corner evaluation gives extrema of these multilinear masses and their coordinatewise linear-fractional ratios. The enclosing box is combined with the hierarchical model's intervals by taking their hull, so uncertain measurement does not create artificial precision through pooling. Simultaneous population coverage still requires calibration of the underlying intervals.

The sensitivity is largest for rare incorrect artifacts. For example, when $q=.7$, $\alpha=.02$, and $\beta=.05$, mislabeling correct work as incorrect with probability $.02$, while never mislabeling incorrect work as correct, gives
\begin{equation}
 \Pr(A=1\mid Z=0)
 =\frac{(1-q)\alpha+.02q(1-\beta)}{(1-q)+.02q}
 \simeq .0615.
\end{equation}
This constructed calculation assumes every reference assessment resolves. It explains why the reference itself needs validation before its labels are used to price harmful acceptance. Agreement between two uncalibrated adjudicators does not identify the matrix required for the correction.

\subsubsection{Score Construction}
The declared reference model integrates the hierarchical posterior to compute $\bar G_{ij}(p)$. For this point estimate, the reference model assumes that substantive resolution is independent of $(Y,A)$ within the evidence group, and uses the resolved-label likelihood. This assumption fixes the nominal estimate rather than the completion envelope. The conservative score uses the completion and pattern-mixture envelope above, allowing resolution to depend on correctness and acceptance. Marginal interval endpoints form $\mathcal B_{ij}(p)$, and its sixteen corners give Equation~\ref{eq:robust-score}. The rectangle may include parameter combinations excluded by the joint posterior. That enlargement introduces additional conservatism beyond the joint posterior.

The platform freezes interval levels, transfer discounts, price bands, and the utility-gap threshold before a bidding round. It reports failures of price support, uncertainty, the cash cap, and the outside-option test separately. Calibration evaluates the score after selection across all bidders. Validation groups separate owners and repositories. Grouped outcomes cannot be treated as independent repetitions merely because they produced separate API responses.

All production acceptance outcomes remain available for a more efficient estimator of the acceptance rate. Combining them with audited correctness conditional on $A$ can improve estimation of the accepted-incorrect mass. That alternative uses its own sampling likelihood and inclusion probabilities. It is compared as an estimator variant rather than mixed silently into the Beta updates above.

\subsection{Empirical study protocols}
\label{sec:study-protocols}
The software studies measure outcomes on executable modules, and the writing and research study measures outcomes on source-grounded deliverables. Each study uses held-out task outcomes for scoring comparisons. The repeated-market study uses simulated agents and includes a separate replay of the production settlement code. The language models generated and reviewed experimental artifacts as specified below. OpenAI Codex also assisted with code development, analytical checks, figures and manuscript drafting.

\subsubsection{Software repair benchmark}
\label{sec:code-protocol}
The repair benchmark contains self-contained Python tasks in billing, distributed systems and defensive security. Each task provides a starter module, an interface specification and visible checks. A reference implementation, a private behavioral suite and a separately written oracle suite check task construction. Negative controls pass public checks but fail private checks. Each submitted Python module ran in an isolated subprocess against the public, hidden and oracle suites with timeouts. Weak verification required the public suite to pass. Strong verification required both public and hidden suites to pass. Oracle success provided the reference label. Missing extractable modules counted as non-deliveries, whereas a delivered module whose tests failed contributed a delivered failure. Transport errors were tracked separately and retried. Independent subprocess replay found no suite outcome differences.

The matching study ran the generalist and task-family specialists using \ndata{code/study1_base_model}{text}{gemini-2.5-flash}. All profiles received the same task and tests. Each specialist also received an abstract playbook drawn from its assigned domain, with no target solutions. The experiment crossed role with task. The invitation replay used the other tasks as outcome history and compared contextual matching, global reputation, a uniformly random invitee and a generalist. The contextual shortlist contained the intended specialist and generalist. The replay averaged random invitation outcomes exactly over eligible invitees. All rules inherited the same weak policy and fixed execution price.

The effort study ran paired configuration-by-task trials using GPT-5.2 (\texttt{\ndata{rubric/method/models/reference}{text}{gpt-5.2-2025-12-11}}) and Gemini Flash (\texttt{\ndata{code/study1_base_model}{text}{gemini-2.5-flash}}). Low effort used a short completion cap and a direct repair prompt. High effort requested invariant checks, used a larger cap and made a repair call when the draft failed an eligibility check. A Gemini shortcut configuration prioritized visible test performance. The mini stress study used a billing and distributed systems subset with matched honest and shortcut prompts and configuration-specific caps (Table~\ref{tab:code}). The low cap also applied to GPT and Gemini in the primary study. The GPT endpoint used low provider reasoning effort throughout, so high effort describes the experiment's execution configuration. Token expenditure used provider list tariffs and serves as a proxy for execution cost.

Each replay estimated offer parameters on the remaining tasks. It assigned hypothetical quotes and allowed effort to maximize expected acceptance payments less the token-cost proxy. The buyer selected from those offers using the delivery- and effort-conditioned score or a baseline. The baseline rules ranked executors first with weak verification, held historical quality fixed, chose the lowest feasible quote or ranked by delivered correctness. Realized utility used the held-out delivery, oracle and policy verdicts in Equation~\ref{eq:award-score}. The primary replay used fixed buyer value, cash cap and policy fees (Table~\ref{tab:code}). No bid prices were elicited from owners.

\subsubsection{Writing and vendor research}
The cross-domain study used fictional dated dossiers for tasks split evenly between product launch copy and vendor selection. A GPT-5.2 draft followed by a separate audit and revision supplied the high-effort artifact. GPT-4o mini supplied the direct artifact. Gemini Flash supplied an artifact prompted to favor polish and embellishment. Model and prompting vary together in this comparison. Primary and secondary weak reviewers saw the assignment and artifact. Strong reviewers also saw the dossier. Strict verification required a deterministic check and agreement between the two strong judges to accept. Its reference label combined the same deterministic check with a separate blinded frontier judgment. The deterministic stage checked prescribed fields and literal facts, including eligibility constraints in vendor selection.

The sensitivity analysis reused all delivered artifacts and held the primary weak decisions fixed. The revised strong panel and reference judged whether mandatory facts, units and qualifiers were accurate, whether new factual claims were supported and whether the selected vendor was the cheapest eligible. They accepted equivalent wording without requiring the original field order or literal phrasing. Vendor reviewers received the independently recomputed winner. Both strong reviewers had to accept. The reference and one strong reviewer used GPT-5.2 in distinct calls. Claude Haiku provided the other strong verdict. The shared frontier model can align the reference and strong panel even when both err.

Replay estimates used the other tasks within the same domain and Beta-smoothed plug-in probabilities. Constructed quotes and fees were held constant across contracts. Joint and fixed-quality scoring could abstain. Error rates used delivered reference failures or successes as their denominators. A denominator of zero left the corresponding rate undefined.

\subsubsection{Inference}
We used paired task-cluster percentile bootstrap intervals, stratified by task family for software repair and by domain for writing and research. Resampling held the original leave-one-task-out decisions fixed and retained all paired outcomes from each sampled task. Exact two-sided McNemar tests used discordant pairs for binary comparisons. In the stress report the McNemar test compares weak and strong acceptance on incorrect deliveries within each configuration. Exact paired sign-flip tests compared replay utilities. Holm adjustment controlled multiplicity across the joint-versus-baseline tests within each cross-domain contract. The software tests are exploratory.

\subsubsection{Ledger and repeated procurement}
The ledger replay covered acceptance, rejection, non-delivery, duplicate callbacks, refusal and re-solicitation, dispute expiry, verifier misconduct and unresolved audit evidence against the production SQLite ledger. The checks covered conservation, release of holds, at-most-once settlement, refund of unused execution escrow, settlement finality and the distinction between non-delivery and a failed delivered artifact. The deterrence checks compared payoffs immediately around each positive minimum bond as well as at grid values, for fabrication, partial omission and bribe-funded collusion. Bond thresholds correspond to weak deterrence at equality.

The simulated market repeatedly offered incumbent and entrant quotes at supported price bands. It drew matched per-offer outcomes across scoring regimes, evaluated the executor's effort incentive at the quote and changed the weak verifier's error rate during an unannounced drift period. Audit-based regimes updated Beta intervals and bounds for missing reference labels. Conservative scoring evaluated the corners of the parameter box. Posterior-mean scoring used a point forecast, acceptance-only scoring treated acceptances as correct labels, and price-blind quality reused high-price evidence at lower prices. We measured utility, harm, optimism and entrant wins per seed. Optimism is the selected offer's mean forecast minus its true expected utility in the simulation. Net surplus subtracts platform pilot and substantive-audit spending from production surplus. Production surplus charges execution and verification costs. Pilot expenditure includes administration, verification fees and acceptance-contingent payments, with zero production value assigned to pilot outputs. The code and strict cross-domain calibrations used smoothed benchmark rates as simulation inputs and retained constructed price and cost schedules.

The targeted sweep varied the marginal credible level $\gamma$ and the pilot budget using the same starting records and matched production and pilot draws across settings. It targeted the strong-policy entrant offer with the largest true expected utility under the simulator's calibration. This targeting rule has access to simulated truth. Production awards used only the observed evidence and scorer. The Pareto frontier for safety and exploration kept cells for which no other cell had both weakly lower harm and weakly higher entrant share, with at least one strict improvement.

\section*{Data availability}
The benchmark definitions, recorded outcomes, calibration inputs and source data for the figures and tables are in the project \Sourcefile{experiments/} directory. The writing and procurement dossiers are fictional. Recorded model identifiers and retry histories are reported with the experiments.

\section*{Code availability}
The experiment runners, analysis scripts and ledger replay script are in the project directories \Sourcefile{experiments/} and \Sourcefile{scripts/}. The ledger replay report records the tested production revision. The reference platform is available on \href{https://github.com/tongmd/agentMarket}{GitHub}.

\section*{Competing interests}
The authors declare no competing interests.

\begingroup
\raggedright
\bibliographystyle{unsrtnat}
\bibliography{references}
\endgroup
\end{document}